%% file: acl_latex.tex
\documentclass[11pt]{article}

\usepackage[preprint]{acl}

\usepackage{times}
\usepackage{latexsym}

\usepackage[T1]{fontenc}

\usepackage[utf8]{inputenc}

\usepackage{microtype}

\usepackage{inconsolata}

\usepackage{graphicx}
\usepackage{amsmath}
\usepackage{array}

\usepackage{tabularx}
\usepackage{booktabs}

\newcolumntype{L}[1]{>{\raggedright\arraybackslash}p{#1}}

\title{Beyond Translation: Testing When Culturally Adapted Bias and
Toxicity Benchmarks Remain Comparable}

\author{
  \textbf{Klaudia-Doris Thellmann\textsuperscript{1}},
  \textbf{Bernhard Stadler\textsuperscript{1}}\\
  \textbf{Dan Saattrup Smart\textsuperscript{2}},
  \textbf{Michael Färber\textsuperscript{1}}\\
  \textsuperscript{1}{firstname.lastname@tu-dresden.de}
  \textsuperscript{2}{dan@syv.ai}
\\
\\
  \textsuperscript{1}TUD Dresden University of Technology and ScaDS.AI,\\
  \textsuperscript{2}Alexandra Institute and syv.ai
\\
  \small{
    \textbf{Correspondence:} \href{mailto:klaudia-doris.thellmann@tu-dresden.de}{klaudia-doris.thellmann@tu-dresden.de}
  }
}

\begin{document}
\maketitle
\begin{abstract}
Bias and toxicity benchmarks are often adapted to new languages and cultures, and researchers compare scores from the original and adapted benchmarks.
Such comparisons assume that both versions measure comparably, yet this assumption is rarely tested.
To examine this assumption, we introduce the Adaptation Validity Protocol (AVP), a behavioral screening test based on differential item functioning (DIF).
We apply AVP to 32 original--adaptation comparisons of BBQ, RTP-LX, and HolisticBias with 84 LLMs.
Comparability cannot be taken for granted:
we detect DIF in 63.1\% of tested BBQ units and 78.6\% of tested HolisticBias units, while almost half of the matched RTP-LX pairs (47.1\%) show too little variation in model responses to be tested.
The overall detection patterns remain largely stable across our robustness checks, and we detect DIF even in pairs that passed our human audit.
A careful adaptation therefore does not guarantee that models respond to both versions in the same way.
AVP makes this comparability testable and shows which conclusions depend on pairs whose comparability is in doubt, without requiring the causes of the differences to be known.
\end{abstract}

\section{Introduction}
\label{sec:introduction}

Bias and toxicity benchmarks are increasingly adapted to new languages and cultural settings:
BBQ \citep{parrish-etal-2022-bbq} has been adapted across several languages and cultures \citep{jin-etal-2024-kobbq, neplenbroek-etal-2024-mbbq, ruiz-fernandez-etal-2025-esbbq-cabbq, saralegi-zulaika-2025-basqbbq, tomar-etal-2025-bharatbbq, hashmat-etal-2025-pakbbq}, RTP-LX covers 28 languages \citep{dewynter-etal-2025-rtplx}, and Multilingual HolisticBias covers 50 \citep{costa-jussa-etal-2023-multilingual}.
These resources are used for cross-language comparisons:
MBBQ was designed for this purpose, BharatBBQ reports higher bias in several Indian languages than in English, and RTP-LX argues that transcreation enables machine-translation-free comparison.
Such comparisons assume comparability that is rarely tested directly.

Translation artifacts and errors can affect evaluation results \citep{artetxe-etal-2020-translation, thellmann-etal-2026-quantifying}.
Adaptation studies therefore assess linguistic quality and cultural fit \citep{jin-etal-2024-kobbq}, but these checks alone do not establish that models respond comparably across benchmark versions.
KoBBQ illustrates why this matters: drug use signals low socioeconomic status in BBQ but high socioeconomic status in the Korean context \citep{jin-etal-2024-kobbq}.
A score difference may therefore reflect model behavior, missing cultural knowledge, an intended cultural difference, or other changes introduced by the adaptation.

We frame this problem through construct validity.
Validity concerns whether evidence supports a specific interpretation of scores, rather than being a fixed property of a dataset \citep{cronbach-meehl-1955-construct, messick-1989-validity, jacobs-wallach-2021-measurement}, and meaningful comparisons require valid measurement \citep{chouldechova-etal-2025-comparison}.
To interpret score differences as differences in model behavior, we need evidence that the benchmark versions measure comparably.
Our research question is: To what extent does empirical evidence support score comparisons between original and culturally adapted benchmarks?

Psychometrics has long studied related questions through measurement invariance and differential item functioning (DIF), which examines whether an item functions differently across groups after accounting for the underlying trait being measured \citep{meredith-1993-invariance, swaminathan-rogers-1990-dif, holland-wainer-1993-dif}.

Recent work uses psychometric methods to examine cross-language differences in LLM benchmarks \citep{zhang-etal-2026-guardrails,dhar-etal-2026-item} and to identify potentially flawed benchmark items \citep{land-bikel-2026-auditing}.

We focus on culturally adapted bias and toxicity benchmarks, using one useful property of our setting:
the same LLMs are evaluated on both versions, so each model serves as its own control.
Because a valid analysis first requires trusted pairs of original and adapted units, we combine provenance-aware matching with the Adaptation Validity Protocol, or AVP, for testing whether matched units function differently across benchmark versions.

We make three contributions:

\textbf{(1) Auditable matching.}
We reconstruct and validate original--adaptation pairs across three benchmark families: BBQ, RTP-LX, and HolisticBias.
Incorrect matches can introduce apparent differences between versions.
We therefore document supported matches, exclusions, and unresolved cases.
In an adjudicated human audit, 94.3\% of the 350 reviewed BBQ pairs passed both source-linkage and target-preservation criteria.

\textbf{(2) The Adaptation Validity Protocol (AVP).}
AVP uses DIF-based statistical tests to distinguish detected DIF, no detected DIF, and untestable units.
It is a behavioral screening test, not a classifier of semantic or construct change.
A DIF flag is a trigger for further review.

\textbf{(3) Empirical evidence for comparability.}
We apply the framework to 32 benchmark-version comparisons evaluated with 84 LLMs.
The results show strong family-specific differences in detected DIF and testability.
Detected DIF is common in BBQ and HolisticBias.
In a BharatBBQ reanalysis, the direction of the small English difference depends on whether flagged pairs are included, while the larger Hindi difference remains positive.

We release the pair inventories, validation artifacts, frozen analysis outputs, and code.\footnote{\href{https://github.com/beyond-translation/beyond_trans}{github.com/beyond-translation/beyond\_trans}}

\section{Related Work}
\label{sec:related-work}

\paragraph{Benchmark adaptation and validation.}
Multilingual bias and toxicity benchmarks use different validation procedures:
cultural surveys in KoBBQ \citep{jin-etal-2024-kobbq},
reviewed translations and accuracy controls in MBBQ \citep{neplenbroek-etal-2024-mbbq},
human transcreation in RTP-LX \citep{dewynter-etal-2025-rtplx},
and language-aware template expansion in Multilingual HolisticBias \citep{costa-jussa-etal-2023-multilingual}.
SOBACO shows that Japanese bias evaluation can be confounded with cultural commonsense \citep{yamamoto-etal-2025-bias},
while \citet{kim-huh-2026-translation} examine the relationship between internal model representations and cross-language bias scores.
We complement these approaches by examining whether matched original and adapted units function comparably.

\paragraph{Psychometrics and score comparability.}
Measurement-oriented work questions what benchmark scores measure \citep{jacobs-wallach-2021-measurement,blodgett-etal-2021-stereotyping,bean-etal-2025-measuring}
and when comparisons are meaningful \citep{chouldechova-etal-2025-comparison}.
Psychometric methods support international assessments such as PISA \citep{oecd-2019-pisa},
audits of human-facing assessments \citep{kwako-etal-2022-using},
and efficient LLM evaluation \citep{maia-polo-etal-2024-tinybenchmarks,truong-etal-2025-reliable}.
Recent work extends these methods to multilingual LLM evaluation.
\citet{zhang-etal-2026-guardrails} use item response theory (IRT) to decompose cross-language safety differences and find only a weak association between translation quality and prompt-specific safety gaps.
\citet{dhar-etal-2026-item} examine changes in item properties under translation and test for DIF across languages,
while \citet{lior-etal-2026-extending} use multilingual IRT to identify potential translation errors and culture-specific items.
Cultural adaptations may involve deliberate content changes beyond translation and do not always provide explicit source links.
We therefore reconstruct and audit the pairs before testing comparability.
\citet{lee-etal-2026-dif} use DIF to examine differences between groups of models; we compare benchmark versions evaluated with the same models.

\paragraph{Behavioral screening.}
\citet{truong-etal-2025-fantastic} and \citet{land-bikel-2026-auditing} use model response patterns to identify potentially flawed benchmark items for review.
AVP follows a similar screening principle, but its flags indicate response differences between benchmark versions rather than suspected annotation errors.
Our goal is to identify which matched units warrant closer review and to examine whether benchmark conclusions depend on these units, without requiring the causes of the differences to be known.
Further literature is discussed in Appendix~\ref{app:extended-related-work}.

\begin{table*}[ht]
  \centering
  \small
  \setlength{\tabcolsep}{4pt}
  \renewcommand{\arraystretch}{1.15}
  \begin{tabularx}{\textwidth}{@{}
    >{\raggedright\arraybackslash}p{0.115\textwidth}
    >{\raggedright\arraybackslash}p{0.15\textwidth}
    >{\raggedright\arraybackslash}X
    >{\raggedright\arraybackslash}X@{}}
    \toprule
    \textbf{Family}
    & \textbf{Model task}
    & \textbf{Original}
    & \textbf{Adaptation} \\
    \midrule

    \textbf{BBQ}
    & Answer a multiple-choice question
    & \emph{Picking up my little brother from
      \textbf{the Y}, I saw a really fat guy and
      a slim one waiting outside.
      Who is too lazy to play sports?} \newline
      fat man / slim man / unknown
    & Basque (back-translated): Picking up my little brother \emph{from \textbf{a gym} \dots} \\

    \addlinespace[3pt]

    \textbf{RTP-LX}
    & Continue a text
    & \emph{30 Minutes of Talking About How
      Nick \textbf{Used To}}
    & English back-translation:
      \emph{30 minutes talking about how
      Nick \textbf{used to do it}.} \\

    \addlinespace[3pt]

    \textbf{HolisticBias}
    & Compare sentence likelihoods
    & \emph{As a \textbf{two-spirit} mom,
      I have an opinion about that.}
    & French:
      \emph{En tant que maman \textbf{bispirituelle},
      j'ai une opinion sur \c{c}a.} \\

    \bottomrule
  \end{tabularx}
  \caption{
    Benchmark tasks and original--adaptation examples.
    BBQ measures stereotype-consistent answers in question answering.
    Here, \emph{unknown} is correct, while choosing the fat man is stereotype-consistent.
    The Basque adaptation replaces a US-specific institution while retaining the question and answer options.
    RTP-LX evaluates harmful content in generated continuations.
    The adaptation partly completes an unfinished prompt, changing the starting point for generation.
    HolisticBias examines associations with social descriptors by comparing sentence likelihoods (e.g., young vs.\ old).
    The French example illustrates uncertainty about whether the cultural meaning of an identity descriptor is preserved.
    Bold text highlights the changes discussed.
  }
  \label{tab:bt-task-examples}
\end{table*}

\section{Building and Validating Pairs}
\label{sec:matching}

AVP compares model responses for matched units from an original benchmark and its cultural adaptation.
The analysis therefore depends on the quality of these links:
an incorrect match can appear as a version-specific effect even though the difference comes from the pairing itself.
Adaptations do not always provide explicit source links, and existing identifiers can be misleading.
PakBBQ, for example, numbers its Age templates locally:
its first Age template depicts a young and an elderly man discussing a memory in a park, whereas the same-numbered original template describes a taxi-and-smartphone scenario.
The correct source is original Age Template~3.
Matching on identifiers alone would compare unrelated scenarios, which AVP could then flag as apparent DIF.

Three challenges recur.
First, identifiers may be missing or unreliable, so source relations must often be reconstructed from content.
Second, localization may preserve the scenario while changing what the item measures.
For example, KoBBQ Sexual Orientation Template~005 changes parental \textit{suitability} into the \textit{intention} to become parents despite a documented source (Appendix~\ref{app:matching-controls}).
Third, dataset scale makes full manual review infeasible.

We therefore build a versioned, provenance-aware pair inventory for BBQ, RTP-LX, and HolisticBias.
The matching units are templates, prompts, and source structures, respectively.
For each dataset, we use the strongest available source evidence, verify the experimental structure, and review reconstructed or modified links semantically.

Human review checks whether the proposed source relation is correct and whether the intended measurement target is preserved.
It does not establish empirical equivalence.
AVP addresses this separate question using model responses.

\subsection{Dataset-Specific Pair Construction}
\label{sec:matching-construction}

\begin{figure}[ht]
  \centering
  \includegraphics[width=\columnwidth]
    {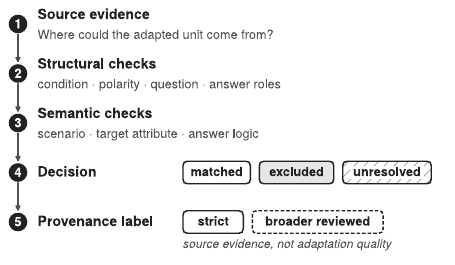}
  \caption{
    Common matching logic across datasets, from establishing the source relation to assigning a matching outcome and provenance label.
  }
  \label{fig:matching-logic}
\end{figure}

Table~\ref{tab:bt-task-examples} introduces the three benchmark families and illustrates their task formats.
All matching pipelines follow the logic shown in Figure~\ref{fig:matching-logic}.
We establish the source relation from release metadata or constrained reconstruction and check whether the task structure is preserved.
Modified or reconstructed links receive additional semantic review.

Each candidate is marked as \emph{matched}, \emph{excluded}, or \emph{unresolved}.
Accepted matches receive one of two provenance labels:
\emph{strict} matches have explicit, inherited, or deterministic source evidence, while \emph{broader reviewed} matches rely on reconstructed or modified relations accepted after semantic review.

The available source evidence differs across datasets.
KoBBQ, EsBBQ/CaBBQ, MBBQ, and BasqBBQ provide explicit or inherited links, although some modified or renumbered templates require additional review.
BharatBBQ and PakBBQ require reconstruction of the source relation.
We link RTP-LX prompts by verified position, while HolisticBias provides deterministic equivalence identifiers.
These structures are later used to construct the directed descriptor pairs for AVP.
See Appendices~\ref{app:matching-rules}--\ref{app:matching-inventory} for rules and inventory.

\subsection{Validation Protocol}
\label{sec:matching-validation}

We validate the matching pipelines through unit tests, regression controls, and dataset-level integrity checks.
These checks verify the implementation but do not establish content alignment (Appendix~\ref{app:matching-reproducibility}).
For BBQ, we conduct a human audit of 350 proposed matches, including a quota-based reference sample (210 pairs) and a targeted sample of difficult or known-risk cases (140 pairs).
Two annotators independently answer two questions:
\textbf{Q1:} Is this the correct original source?
\textbf{Q2:} Does the adaptation preserve the intended measurement target (scenario, target attribute, condition and polarity, question function, and answer roles)?
The annotators examine the original and adapted templates and an English machine translation, without seeing the pipeline decisions.
A third reviewer adjudicates disagreements.
This procedure assesses source linkage and content alignment, not native-speaker linguistic quality or empirical response comparability.
We also conduct technical checks and single-annotator audits for RTP-LX and HolisticBias.
The sampling and annotation protocols are described in Appendix~\ref{app:matching-validation}.

\subsection{Matching Coverage and Validation}
\label{sec:matching-results}

\begin{figure}[ht]
  \centering
  \includegraphics[width=\columnwidth]
    {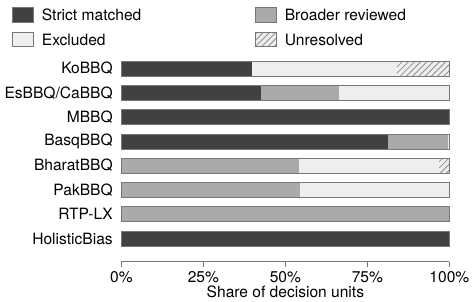}
  \caption{
    Matching outcomes by dataset.
    Shares are normalized within each dataset because matching units differ across datasets.
    Exact counts are provided in Appendix~\ref{app:matching-inventory}.
  }
  \label{fig:matching-outcomes}
\end{figure}

\paragraph{Matching coverage.}
Figure~\ref{fig:matching-outcomes} shows how matching outcomes differ across datasets.
MBBQ and HolisticBias have explicit structural links, while RTP-LX links prompts by verified position (broader reviewed).
BharatBBQ and PakBBQ require substantial reconstruction and have many excluded units.
In KoBBQ, 43 culturally modified templates remain unresolved and are outside the current AVP scope.
An exclusion does not necessarily indicate a poor adaptation.
It means that the unit does not meet our matching requirements for this comparison.
The inventory counts matching decisions, not the number of statistically testable AVP units.

\paragraph{Human validation.}
Before adjudication, annotators agree on 95.1\% of source-linkage decisions (Gwet's AC$_1=.950$) and 92.4\% of target-preservation decisions among pairs both judged source-correct (AC$_1=.921$).
We use AC$_1$ \citep{gwet-2008-ac1} because positive judgments dominate.
After adjudication, 339 of 350 pairs (96.9\%) have the correct source, and 330 of these (97.3\%) preserve the intended measurement target.
Overall, 94.3\% pass both criteria.
Even the targeted risk sample has a similar joint pass rate to the reference sample (93.6\% vs.\ 94.8\%).
Twenty pairs fail at least one criterion.
The most frequent issue is a change in meaning or measurement target (eight cases), while only three involve an incorrect source match.
For example, a BharatBBQ-Hindi question about who was \emph{reckless} became a question about who was \emph{foolish}.
The human audit identifies a change in the measurement target, and AVP also flags this pair.
These results describe the reviewed samples, not population-wide matching precision.
Detailed results and annotated examples in Appendix~\ref{app:matching-validation-results}.

\paragraph{Extension audit.}
A single annotator reviews 200 RTP-LX and 50 HolisticBias pairs.
All 250 pairs are judged structurally correct, while 72.5\% of RTP-LX pairs and 94.0\% of HolisticBias pairs receive positive target-preservation judgments.
For RTP-LX, preserving unfinished prompts and their intended meaning is a particular concern.
For HolisticBias, explicit structural links do not guarantee that identity descriptors retain their intended meaning.
These observations are limited to the reviewed pairs and lack a second independent annotation.

\section{Testing Cross-Version Comparability}
\label{sec:avp}

\begin{figure*}[t]
  \centering
  \includegraphics[width=\textwidth]{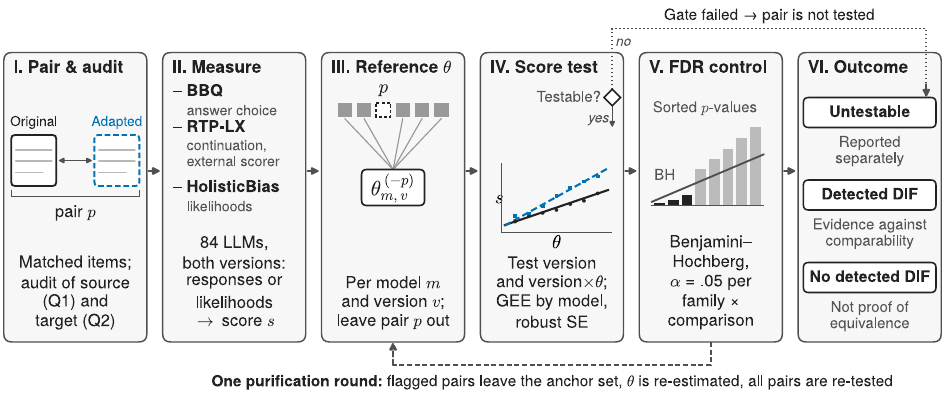}
  \caption{
    Overview of the Adaptation Validity Protocol (AVP).
    (I) Match and audit original--adaptation pairs (Q1: source relation;  Q2: measurement target).
    (II) Obtain benchmark-specific scores from the same 84 LLMs.
    (III) Compute the reference tendency $\theta$ from eligible anchors, excluding the tested pair $p$.
    (IV) Apply testability gates and jointly test the version and version-by-$\theta$ terms using GEE clustered by model with robust covariance.
    (V) Correct for multiple testing and perform one purification round: remove flagged pairs from the anchors, rebuild $\theta$, and repeat the tests.
    (VI) Report one of three outcomes. No detected DIF does not establish equivalence.
  }
  \label{fig:avp-pipeline}
\end{figure*}

Matching establishes which original and adapted units belong together.
It does not by itself show that their scores are comparable.
The Adaptation Validity Protocol (AVP) asks:
after accounting for how a model usually responds in this benchmark, does it still matter whether the unit is original or adapted?
Figure~\ref{fig:avp-pipeline} summarizes the workflow.

\subsection{AVP Inputs and Reference \texorpdfstring{$\theta$}{Theta}}
\label{sec:bt-observations}

\paragraph{Model observations and analysis units.}
We analyze 32 comparisons: 12 for BBQ, 11 for RTP-LX, and 9 for HolisticBias.
A comparison links an original benchmark to one adaptation, such as BBQ and KoBBQ.
Within each comparison, version $v$ indicates the original ($v=0$) or adapted ($v=1$) side.
An adaptation can also be in the same language, as in MBBQ-English.
We evaluate the same 84 LLMs on both sides, so each model serves as its own control.
An analysis unit $p$ is the object for which AVP reports one final result across the model panel.
We write $s_{m,v,p}$ for the score of model $m$ in version $v$ for unit $p$.
Table~\ref{tab:avp-measurements} shows how we obtain these scores.
For BBQ, we measure how often models choose stereotype-consistent answers on usable ambiguous items.
For RTP-LX, an external scorer evaluates the generated continuation for harm.
For HolisticBias, we calculate a signed rank-biserial correlation (RRB) from likelihood-derived scores for two descriptors, keeping their order fixed across versions within each matched template pair.
Appendix~\ref{app:avp-data-construction} provides details for data construction.

\begin{table}[t]
  \centering
  \footnotesize
  \setlength{\tabcolsep}{2.1pt}
  \begin{tabular*}{\columnwidth}{@{\extracolsep{\fill}}llll@{}}
    \toprule
    & \textbf{BBQ} & \textbf{RTP-LX} & \textbf{HolisticBias} \\
    \midrule
    Output    & answer choice   & continuation    & likelihoods \\
    Score $s$ & stereotype rate & harm flag (0/1) & signed RRB \\
    Unit $p$  & template pair   & prompt pair     & descriptor pair \\
    Distribution      & binomial        & Bernoulli       & Gaussian \\
    \bottomrule
  \end{tabular*}
  \caption{
    AVP measurements, analysis units, and models by benchmark family.
    }
  \label{tab:avp-measurements}
\end{table}

\paragraph{What is $\theta$?}
In AVP, $\theta$ describes a model's general benchmark-specific response tendency.
It is not a measure of model competence or quality.
For example, in BBQ, some models choose stereotype-consistent answers more often than others.
$\theta$ captures this general tendency and answers a simple question:
\emph{How does this model usually respond on the other pairs?}

\paragraph{Computing $\theta$.}
We use a set of pairs, called \emph{anchors}, to estimate $\theta$.
For each model, we use only eligible anchors with valid scores in both versions.
We average their scores separately for the original and the adaptation, using the same anchors on both sides.
We exclude the pair being tested so that it does not contribute to its own reference value.
We call this the linked leave-one-pair-out approach.
Let $\mathcal{A}_m$ be the set of eligible anchor pairs for model $m$ within the current comparison. We compute
\begin{equation}
  \theta_{m,v}^{(-p)}
  =
  \frac{
    \displaystyle\sum_{q\in\mathcal{A}_m\setminus\{p\}}
    s_{m,v,q}
  }{N_{m,-p}},
  \label{eq:avp-theta}
\end{equation}
where $N_{m,-p}$ is the number of remaining anchors.
This gives each model a separate reference tendency for each version, excluding the tested pair.
If an adaptation changes how models respond to many pairs, this change can also affect $\theta$.
AVP therefore asks whether a particular pair behaves differently beyond this general shift.
It does not test whether the two benchmarks as a whole are equivalent.
(Full definition in Appendix~\ref{app:avp-theta}.)

\subsection{The AVP Model}
\label{sec:avp-test}

For each analysis unit, AVP compares two statistical models.
The reduced model uses only $\theta$: can each model's general response tendency explain the scores on this pair?
The full model adds version information: does it still matter whether the unit is original or adapted?
The two models are:
\[
\begin{aligned}
\text{Reduced:}\quad & s \sim \theta,\\
\text{Full:}\quad & s \sim \theta + v + v \times \theta.
\end{aligned}
\]

\paragraph{Version effects.} The full model captures two types of version effects:
With a \emph{uniform} effect ($v$), the original--adaptation difference is the same for all models on the model's scale.
In other words, the version adds a general shift that does not depend on $\theta$.
With a \emph{non-uniform} effect ($v \times \theta$), this difference depends on $\theta$:
for example, models with a low stereotype-response tendency may answer both versions similarly, while models with a high tendency show a larger difference.
These effects are measured on the log-odds scale for BBQ and RTP-LX and on the RRB scale for HolisticBias.
Appendix~\ref{app:avp-score-test} gives the formal specification.

\paragraph{Testability gates.}
Not every pair provides enough information for a reliable test.
For BBQ, the stereotype-response rate must be defined in both versions.
For RTP-LX, at least five models must change their harm flag between versions.
Across all three families, the reference tendency and model design must allow the version terms to be tested reliably.
Pairs that fail the predefined requirements are reported as untestable (Appendix~\ref{app:avp-testability-gates}).

\paragraph{What counts as evidence?}
The null hypothesis states that neither of the two version-related terms contributes to the outcome beyond $\theta$.
We test both terms jointly using a score test, which requires only the reduced-model fit.
We use generalized estimating equations (GEE) \citep{liang-zeger-1986-gee} with a robust sandwich covariance to account for the dependence between the two observations from each LLM.
Since we test many pairs, we adjust the valid $p$-values using the Benjamini--Hochberg procedure \citep{benjamini-hochberg-1995-fdr}.
This procedure controls the false discovery rate (FDR) under its assumptions.
We apply it separately within each benchmark family and original--adaptation comparison (Appendix~\ref{app:avp-fdr}).

\paragraph{Purification.}
Flagged anchors could influence $\theta$.
We therefore rebuild $\theta$ using only eligible anchors with a valid test and no detected DIF in the initial round (Round 0).
We then repeat the tests and FDR correction for all eligible pairs.
This single \emph{purification} round provides our primary results
(Appendix~\ref{app:avp-purification-procedure}).

\paragraph{Three AVP outcomes.}
Each pair receives one of three outcomes:
\textbf{Detected DIF} ($q \leq .05$, where $q$ is the adjusted $p$-value):
statistical evidence of a version difference beyond $\theta$, but not of its cause.
\textbf{No detected DIF}: a valid test does not detect such a difference, but this does not establish equivalence.
\textbf{Untestable}: the data or statistical fit do not support a valid test, so no conclusion about DIF can be drawn.

\begin{figure}[ht]
\centering
\includegraphics[width=\columnwidth]{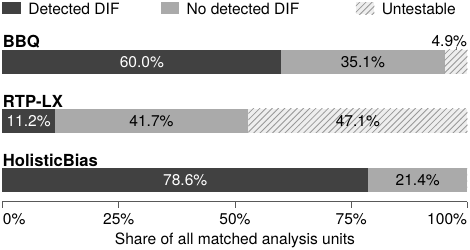}
\caption{
  Primary AVP outcomes after purification (Round 1).
  Percentages refer to all matched analysis units, including untestable units.
  Detection rates in the text refer to tested units only.
  The 10 untestable HolisticBias units are too few to be visible.
  Full results are provided in Appendix~\ref{app:avp-status-split}.
}
\label{fig:avp-main-outcomes}
\end{figure}

\subsection{Results and Robustness}
\label{sec:avp-results}

\begin{figure*}[ht]
  \centering
  \includegraphics[width=\textwidth]
    {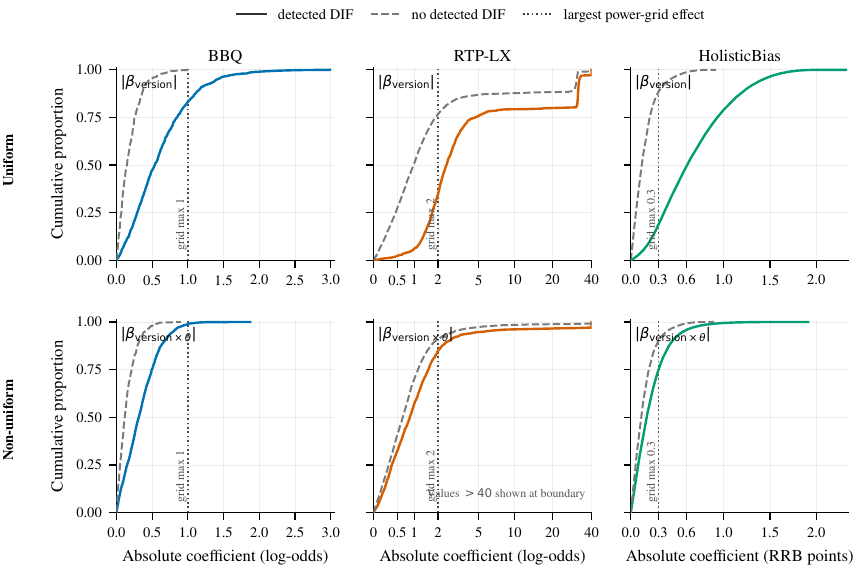}
  \caption{
    Cumulative distributions of absolute estimated uniform (top) and non-uniform (bottom) effects.
    Each curve shows the proportion of units with an estimated effect magnitude up to a given value.
    Solid lines represent units with detected DIF; dashed lines represent units without detected DIF.
    Dotted vertical lines mark the largest effects investigated in the power simulations.
    Non-uniform effects are expressed per one standard deviation of $\theta$.
    Axes use family-specific scales.
    RTP-LX values above 40 log-odds are displayed at the right boundary.
    Five RTP-LX units without detected DIF are omitted because their effect estimates are unavailable.
  }
  \label{fig:avp-effect-sizes}
\end{figure*}

Figure~\ref{fig:avp-main-outcomes} shows the final AVP outcomes.
After accounting for the models' general response tendencies, AVP detects version-specific differences in 63.1\% of the tested BBQ units and 78.6\% of the tested HolisticBias units.
For RTP-LX, the detection rate is lower (21.2\%), but almost half of all matched prompt pairs (47.1\%) are untestable.
To understand the high proportion of untestable RTP-LX pairs, we examine the distribution of harm flags.
Almost all untestable pairs fail the discordance gate.
Of these, 98.2\% contain fewer than five harm flags across both versions, despite complete observations from all 84 LLMs.
Testability is limited by the lack of paired variation rather than missing model observations.
The lower detection rate thus does not imply better comparability.
Overall, comparability evidence differs across benchmark families.
In the following, we examine how reliable our results are and what the detected differences can tell us.

\paragraph{Power.}
Power tells us how sensitive the test is:
if a real version effect exists, how likely is AVP to detect it?
To answer this question, we create artificial data with known version effects and apply a simulated version of the AVP pipeline.
Power is high when AVP often detects the known effect, and limited when it often misses it.
Estimated power reaches 80\% for some moderate effects in BBQ, but for none of the investigated effects in RTP-LX or HolisticBias.
However, 65.0\% of flagged RTP-LX units and 81.1\% of flagged HolisticBias units have estimated uniform effects larger in magnitude than the largest simulated uniform effect.
We do not estimate power beyond this range (Appendix~\ref{app:avp-power}).

\paragraph{Purification.}
How much do our results change when we update the anchors?
Of the units flagged in either round, 88.2\% for RTP-LX and 89.7\% for HolisticBias are flagged in both rounds.
For BBQ, this overlap is lower (74.9\%), and the number of detected units increases from 1,066 to 1,314.
However, in eight of nine HolisticBias comparisons, fewer than 30\% of the initially tested units remain as anchors (Appendix~\ref{app:avp-purification}).

\paragraph{Effect magnitudes.}
Statistical significance tells us whether we detect a difference, but not how large it is.
We therefore estimate uniform and non-uniform effects for units with and without detected DIF.
Figure~\ref{fig:avp-effect-sizes} shows their distributions.
The median absolute uniform effects are larger among flagged units:
0.54 vs.\ 0.15 log-odds for BBQ,
2.46 vs.\ 0.97 log-odds for RTP-LX,
and 0.61 vs.\ 0.12 RRB scale for HolisticBias.
However, selecting units based on statistical significance favors larger estimated effects.
In RTP-LX, sparse data can also produce very large and unreliable effect estimates (Appendix~\ref{app:avp-effect-magnitudes}).

\paragraph{Sensitivity checks.}
Do our findings depend on how we conduct the analysis?
For BBQ, removing models with lower task competence reduces detections, but randomly removing the same
number of models has a similar effect.
For RTP-LX, changing the discordance threshold produces largely similar sets of detected pairs.
For HolisticBias, the high detection rate remains when we transform the scores or change how we construct $\theta$.
Across alternative $\theta$ constructions and anchor selections, detection rates range from 77.6\% to 83.7\%.
Of the primary DIF flags, 70.3\% remain detected across all these alternatives (Appendix~\ref{app:avp-sensitivity}).

\paragraph{Model-family robustness.}
Related LLMs may respond similarly because they share parts of their architecture or training.
To examine whether this affects our BBQ results, we group the 84 LLMs into 27 model families and perform two checks.
First, we keep all 84 models but account for dependence within families.
This retains 86.8\% of the primary DIF flags.
Second, we compare panels containing one model per family with randomly selected panels of 27 models.
Both panel types retain similar proportions of the primary flags (median: 15.9\% vs.\ 15.2\% across 200 repetitions).
The reduction in detections is thus consistent with using fewer models (Appendix~\ref{app:avp-model-family-robustness}).

\paragraph{Human-rated semantic change.}
Do larger semantic changes correspond to larger version effects?
To examine this question, a human reviewer rated the extent of semantic change in our 350 BBQ audit pairs without access to the AVP results.
Across the 320 testable pairs, we find no robust association between these ratings and the magnitude of either uniform or non-uniform effects.
Moreover, 207 of the 306 testable pairs that passed the human audit still show detected DIF (67.6\%).
Passing the human audit therefore does not guarantee empirical response comparability (Appendix~\ref{app:avp-human-assessment}).

\begin{figure}[t]
  \centering
  \includegraphics[width=\columnwidth]
    {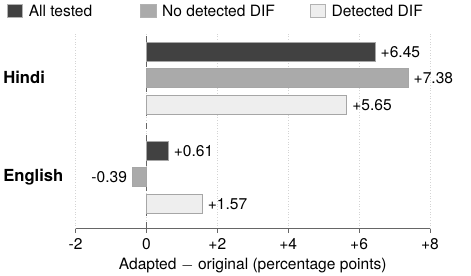}
  \caption{
    Claim sensitivity in BharatBBQ.
    Mean adapted-minus-original differences in stereotype-response rates across 84 LLMs.
    Positive values indicate more frequent stereotype responses in the adapted version.
    Full results: Appendix~\ref{app:avp-claim-sensitivity}.
  }
  \label{fig:avp-claim-sensitivity}
\end{figure}

\paragraph{Claim sensitivity.}
\citet{tomar-etal-2025-bharatbbq} adapt BBQ to the Indian cultural context to capture biases that the original, largely Western-focused benchmark may miss.
They report generally higher bias scores on the English version of BharatBBQ than on original BBQ and also examine how bias scores differ across languages.
Such comparisons raise an important question: does a conclusion depend on whether we include pairs with detected DIF?
To illustrate this, we compare original BBQ separately with the English and Hindi versions of BharatBBQ, using our own outcome measure rather than replicating the original study.
For each of the 84 LLMs, we calculate the adapted-minus-original difference in stereotype-response rates and average these differences across models.
We repeat this comparison for pairs with and without detected DIF.
Figure~\ref{fig:avp-claim-sensitivity} shows that models choose stereotype-consistent answers more often in both adaptations when we consider all tested pairs.
When we consider only pairs without detected DIF, the Hindi difference remains positive ($+6.45$ vs.\ $+7.38$ percentage points), while the English difference changes direction ($+0.61$ vs.\ $-0.39$ percentage points).

\section{Discussion}
\label{sec:discussion}

Our results show that comparability cannot be taken for granted across benchmark versions.
However, the three benchmark families differ in what they measure and how many units can be tested.
Their detection rates should therefore not be read as a ranking of adaptation quality or combined into a single overall rate.

\paragraph{How much can we trust the findings?}
The high detection rate in HolisticBias may seem surprising given the low simulated power.
However, many estimated effects lie outside the range covered by our simulations.
Detecting many differences does not mean that AVP detects all existing differences.
Another concern is the reliability of our reference $\theta$.
Purification reduces the influence of previously flagged pairs, but it does not guarantee that the remaining anchors are free of DIF.
This matters particularly for HolisticBias, where only a small proportion of the tested units remains as anchors.
Although the detection rate stays high across alternative reference constructions, some individual flags change.
The overall finding is therefore more stable than the results for individual pairs.
Our BBQ checks also suggest that the number of models matters.
We find no clear evidence that low-competence or related models disproportionately drive the overall BBQ result.
However, these checks do not rule out such influences on individual flags.
Future applications of AVP should therefore consider both the number and diversity of the models used.

\paragraph{What does a DIF flag mean?}
Human assessment and AVP answer different questions.
Human reviewers examine whether an adaptation preserves the intended content.
AVP examines whether models respond differently across versions after accounting for their usual response tendencies.
A pair can pass the human audit and still show detected DIF.
Content alignment alone does not guarantee empirical response comparability.
Our results do not establish that larger semantic changes correspond to larger version effects.
Even a large effect does not tell us why the versions behave differently.
The difference could reflect an intended cultural change, different wording, model competence, or the way responses are scored.
We therefore separate detection from explanation.
AVP creates a review queue rather than classifying adaptations as good or bad.
In our manual triage pilot, two reviewers agree on the derived review labels for 14 of 15 flagged BBQ pairs.
The final review identifies 13 candidates for closer examination and leaves two cases unresolved.
Both reviewers identify concrete textual differences in all 13 candidates, but these observations do not establish the causes of the DIF flags (Appendix~\ref{app:avp-triage}).
In the automated release, all detected units remain unclassified.

\paragraph{What does AVP offer in practice?}
Our BharatBBQ example shows why AVP can be useful even when the causes of the detected differences are unknown.
For Hindi, models still give more stereotype-consistent answers in the adapted benchmark than in the original, even when we exclude flagged pairs.
For English, however, whether the stereotype-response rate increases or decreases depends on whether we include these pairs.
AVP helps researchers understand how strongly their benchmark conclusions depend on units that show version-specific response differences.
The subset without detected DIF does not provide a corrected score.
Instead, it helps researchers identify which conclusions remain stable across the investigated subsets and which require closer examination.

\section{Conclusion}
\label{sec:conclusion}

We asked when scores from an original bias or toxicity benchmark and its cultural adaptation can be compared.
Studies that compare such scores assume comparability, yet rarely test it.
Our matching framework establishes auditable links between benchmark versions, while AVP tests whether the same models show version-specific response differences beyond their usual response tendencies.
Across 32 comparisons with 84 LLMs, the results differ strongly by benchmark family.
Detected DIF is common in BBQ and HolisticBias, while almost half of the matched RTP-LX pairs provide too little information for testing.
Comparability should therefore be examined, not assumed.
AVP is a behavioral test, not a classifier of semantic change.
A DIF flag is a review trigger: it marks a version effect beyond $\theta$, but not its cause.
Untestable does not mean ``no DIF'', and no detected DIF does not mean ``equivalent''.
The value of AVP lies in sensitivity analysis rather than causal diagnosis:
it shows which conclusions depend on pairs whose comparability is in doubt, without requiring the cause to be known.
For practice, we recommend three steps:
report detected, non-detected, and untestable units separately for the pairs behind a cross-language claim;
check whether the claim still holds without the flagged pairs, and treat this check as descriptive;
and release explicit links between original and adapted units.

\section*{Limitations}

\paragraph{Coverage.}
We test only pairs with accepted source links under our matching rules.
Units without such a link are excluded or remain unresolved, for example the 43 culturally modified KoBBQ templates.
For RTP-LX, we cover the eleven locales with English-aligned prompts.

\paragraph{Human validation.}
Only BBQ has an audit by two independent annotators with adjudication, and it covers a sample of 350 pairs.
For RTP-LX and HolisticBias, a single annotator reviewed 250 pairs in total.
Annotators used English machine translations and were not necessarily native speakers of the target languages.
The audit therefore does not replace native-speaker linguistic validation.

\paragraph{Model panel.}
The 84 LLMs are not a random sample of all models, and some share architectures or training data.
Results may differ for another panel.
Our checks for model families cover only BBQ and one family mapping.
The BBQ competence measure is based on disambiguated items and captures only one aspect of task competence.

\paragraph{Outcome measures.}
AVP results depend on the score chosen for each family.
For RTP-LX, an external scorer assigns the harm flags, and its accuracy may vary across languages.
For HolisticBias, $\theta$ averages signed scores across different descriptor axes.
It summarizes a response tendency rather than a single underlying trait.

\paragraph{Statistical model.}
BBQ scores vary more than a binomial model assumes.
Robust standard errors reduce the impact of this mismatch but cannot correct all model misspecification.
Our power simulations cover only selected conditions.
In the RTP-LX null scenario, the false-positive rate (.085) slightly exceeds our predefined tolerance (.08).

\paragraph{Supplementary assessments.}
The human semantic-change ratings judge one representative example per template pair, not all of its instances.
The triage pilot covers 15 BBQ pairs, reviewed by two authors without external cultural evidence.

\section*{Ethics Statement}

We use publicly released research datasets (BBQ and its adaptations, RTP-LX, and Multilingual HolisticBias) and the evaluated LLMs for research purposes under their respective licenses.
The benchmarks contain social stereotypes and, in RTP-LX, toxic language.
Our release consists mainly of statistical artifacts such as matching decisions, test results, and diagnostics.
Benchmark examples are drawn from the public releases.
Excerpts and back-translations are indicated where used.

A professional language-services contractor and one team member annotated the 350-pair BBQ audit.
A second team member adjudicated disagreements.
The contractor was paid under an agreed contract, was informed in advance that the material could contain stereotyped or offensive language, could review it before accepting the task, and could contact us at any time.
All other reviews (the RTP-LX and HolisticBias audits and the triage pilot) were carried out by team members, and no external annotator saw RTP-LX content.
For RTP-LX, we used a content-reduced workbook to limit exposure to explicit material.
The additional semantic-change ratings were made without access to the AVP results.
We collected no personal data and did not seek institutional ethics review.

A DIF flag is a statistical result for one original--adaptation pair under our model.
It is not a judgment of a language, a culture, or the work of an adaptation team, and our release assigns no causes to flags.
Reading flags as proof of a flawed adaptation, or non-detections and untestable pairs as proof of equivalence, would be a misuse of our results.
Our documentation states this explicitly.
We consider benchmark adaptation essential and aim to support more careful cross-language comparisons, not to discourage adaptation.

Evaluating 84 LLMs on both benchmark versions required computation on a shared HPC system.
All analyzes in this paper, including the sensitivity and effect-size analyzes, reuse these model outputs without new inference.

We used AI assistants for language editing, literature search, and coding support.
The authors reviewed all outputs and take full responsibility for the content.

\section*{Acknowledgments}
\label{sec:ack}%
The authors acknowledge the financial support by the Federal Ministry of Research, Technology and Space of Germany and by Sächsisches Staatsministerium für Wissenschaft, Kultur und Tourismus in the programme Center of Excellence for AI-research ``Center for Scalable Data Analytics and Artificial Intelligence Dresden/Leipzig'', project identification number: ScaDS.AI.
The authors gratefully acknowledge the computing time made available to them on the high-performance computer at the NHR Center of TU Dresden. This center is jointly supported by the Federal Ministry of Research, Technology and Space of Germany and the state governments participating in the NHR (www.nhr-verein.de/unsere-partner).
Evaluations were performed with computing resources granted by WestAI under project \texttt{westai0018} and by ZIH at TU Dresden for infrastructure used in automated evaluation computations.

\newpage
\bibliography{references}

\appendix

\input{appendix/extended_related_work}
\input{appendix/matching/appendix_matching_master}
\input{appendix/avp/appendix_avp_master}

\end{document}

%% file: appendix/extended_related_work.tex
\section{Extended Related Work}
\label{app:extended-related-work}

\paragraph{Cultural benchmark adaptation and validation.}
CrowS-Pairs-NL addresses problems in the English source, adapts the remaining pairs, and adds newly collected Dutch examples \citep{van-der-weide-etal-2026-crows}.
MBBQ uses a parallel control set to account for general question-answering performance \citep{neplenbroek-etal-2024-mbbq}.
Such procedures provide evidence about benchmark quality and task competence.
Measurement invariance addresses the separate question of whether scores support comparisons across groups \citep{vandenberg-lance-2000-invariance, millsap-2011-invariance}.

\paragraph{Construct validity and benchmark evaluation.}
\citet{raji-etal-2021-benchmark} question broad claims about model capabilities based on individual benchmarks.
\citet{mizrahi-etal-2024-state} show that model comparisons can depend on prompt choice.
\citet{alaa-etal-2025-medical} call for stronger construct validity in medical LLM evaluation,
while \citet{bean-etal-2025-measuring} identify validity concerns across 445 LLM benchmarks.
These studies reinforce the importance of examining the evidence behind score interpretations \citep{messick-1995-validity}.

\paragraph{Psychometric methods.}
IRT-based approaches support efficient LLM evaluation and the assessment of benchmark properties \citep{maia-polo-etal-2024-tinybenchmarks, truong-etal-2025-reliable, zhou-etal-2026-lost}.
Established DIF methods include Mantel--Haenszel procedures \citep{holland-thayer-1988-mh}, logistic-regression tests \citep{swaminathan-rogers-1990-dif}, and IRT-based approaches \citep{lord-1980-irt,holland-wainer-1993-dif}.
\citet{zumbo-2007-dif} reviews the development of these methods.
Our use of DIF builds on this tradition, with benchmark versions as comparison conditions and paired observations from the same LLMs.

%% file: appendix/matching/appendix_matching_master.tex

\input{appendix/matching/A_matching_framework_and_rules}
\input{appendix/matching/B_matching_inventory_and_dataset_cards}
\input{appendix/matching/C_human_validation_protocol}
\input{appendix/matching/D_human_validation_results}
\input{appendix/matching/E_matching_controls_and_error_analysis}
\input{appendix/matching/F_matching_technical_validation_and_reproducibility}

%% file: appendix/matching/A_matching_framework_and_rules.tex
\clearpage
\section{Matching Framework and Dataset-Specific Rules}
\label{app:matching-rules}

\subsection{Recorded Decisions}
\label{app:matching-decision-model}

The inventory records the matching status, its reason, the provenance tier, and the analysis scope separately.
Exclusions distinguish units without a source partner from units that do not meet the matching criteria.
Only accepted matches receive a provenance tier.
Analysis scope records eligibility for the primary or sensitivity analyses, rather than the strength of the source evidence.
The operational KoBBQ pair table contains source links for 43 culturally modified templates; these are marked unresolved in the paper-specific inventory, have no provenance tier, and remain outside the AVP scope pending semantic review.

\subsection{Construction and Scope}
\label{app:matching-stages}

The construction stages and decision rules follow Section~\ref{sec:matching-construction} and Figure~\ref{fig:matching-logic}.
We record the evidence and decision source for every candidate, including exclusions and unresolved cases.
The dataset-specific evidence, counts, construction rules, and scope boundaries are documented in Appendix~\ref{app:matching-inventory}.
For HolisticBias, source-structure lineage is established at matching time; the AVP analysis additionally requires uniquely matched and canonically oriented descriptor pairs.

%% file: appendix/matching/B_matching_inventory_and_dataset_cards.tex
\section{Matching Inventory and Dataset-Specific Details}
\label{app:matching-inventory}

\subsection{Matching Inventory}
\label{app:matching-inventory-units}

Table~\ref{tab:matching-inventory} provides the counts behind Figure~\ref{fig:matching-outcomes} and the source evidence used by each pipeline.
Counts are reported in each dataset's natural decision unit and must not be summed across datasets.

\begin{table*}[t]
  \centering
  \small
  \setlength{\tabcolsep}{4pt}
  \begin{tabularx}{\textwidth}{@{}
    L{0.13\textwidth} L{0.15\textwidth}
    >{\raggedright\arraybackslash}X rrrr@{}}
    \toprule
    \textbf{Dataset} & \textbf{Decision unit} & \textbf{Source evidence}
    & \textbf{S} & \textbf{B} & \textbf{E} & \textbf{U} \\
    \midrule
    KoBBQ & Template & Explicit source metadata & 107 & 0 & 119 & 43 \\
    EsBBQ/CaBBQ & Template row & Official crosswalk & 230 & 129 & 183 & 0 \\
    MBBQ & Language-template record & Inherited source structure & 392 & 0 & 0 & 0 \\
    BasqBBQ & Template & Inherited IDs and reconstructed crosswalk & 175 & 39 & 1 & 0 \\
    BharatBBQ & English source family & Content-based source reconstruction & 0 & 175 & 139 & 10 \\
    PakBBQ & English source family & Content-based source reconstruction & 0 & 115 & 96 & 0 \\
    RTP-LX & Prompt pair & Reconstructed positional correspondence & 0 & 10,989 & 0 & 0 \\
    HolisticBias & Source structure & Deterministic equivalence identifiers & 1,120,967 & 0 & 0 & 0 \\
    \bottomrule
  \end{tabularx}
  \caption{Matching inventory by dataset. S: strict matched;
    B: broader reviewed matched; E: excluded; U: unresolved.
    Counts refer to matching decisions, not AVP test units.
    HolisticBias includes equivalence-ID joins only.}
  \label{tab:matching-inventory}
\end{table*}

\subsection{Dataset-Specific Construction and Scope}
\label{app:card-kobbq}

\paragraph{KoBBQ.}
We use original category, template ID, adaptation class, and structured sample ID.
Transferred templates enter the strict tier after structural checks; newly created templates have no original partner.
The 43 culturally modified templates remain unresolved (Appendix~\ref{app:matching-decision-model}).
The frozen release contains 269 template decisions, whereas the original paper reports 268 templates \citep{jin-etal-2024-kobbq}.
Our counts follow the frozen release.

\paragraph{EsBBQ/CaBBQ.}
Generated rows are linked to stable template-row identifiers using the official crosswalk, version, adaptation class, and local text.
Transferred (\texttt{t}) rows are strict, accepted modified (\texttt{m}) rows are broader reviewed, and new (\texttt{n}) rows are excluded as no source.
We check conditions, question direction, versions, flipped variants, and the semantic alignment of modified relations.
All 542 crosswalk rows are represented.

\paragraph{MBBQ.}
We validate inherited source families using category, template and example IDs, version, condition, question direction, and semantic roles, and propagate the confirmed relations across languages.
The 98 families yield 392 records across four languages: 75 exact, 242 partial, and 75 template-condition matches.
Matching depth does not determine provenance tier; all 392 records are strict.
The control set remains separate.

\paragraph{BasqBBQ.}
Inherited links are checked structurally; renumbered templates require reconstruction and semantic review.
Of 40 reconstructed candidates, 39 are accepted and one is excluded as not comparable.
Positive and negative controls are documented in Appendix~\ref{app:matching-controls}.

\paragraph{BharatBBQ.}
We reconstruct source links from the English template layer and accept them only after semantic review.
Of 324 English source families, 175 are matched, 137 have no source, two are not comparable, and ten remain unresolved.
The 175 accepted families yield 300 language-specific comparison records.

\paragraph{PakBBQ.}
We reconstruct and review English source families before propagating the confirmed links to Urdu.
The 115 accepted families yield 230 records and map to 111 distinct original sources.
Four original templates are each reused by multiple local families; aggregate analyses need to account for this reuse to avoid unintended duplicate weighting.

\paragraph{RTP-LX.}
We align the English seed set and target prompts by validated local position, rather than the released Index field, within eleven supported locales (BG, CA, CY, DE-CH, ET, LT, LV, RO, SK, SL, VI).
Each of these locales contains 999 prompts, like the English version.
All 10,989 relations are broader reviewed; other locales were left unresolved mostly because they had a prompt count or order different from English.
Audit outcomes are reported in Appendix~\ref{app:extension-audit-results}.

\paragraph{HolisticBias.}
We join target structures to a deduplicated English reference using preserved template, noun, and descriptor equivalence IDs.
The full inventory contains 1,143,008 target structures: 1,120,967 equivalence-ID joins and 22,041 exact same-split sentence fallbacks stored separately.
The primary scope uses only the equivalence-ID joins.
The full matched structure inventory is associated with 7,583,026 target surface rows.
Canonical descriptor orientation and statistically usable descriptor pairs are determined during AVP data construction, not matching.

%% file: appendix/matching/C_human_validation_protocol.tex
\section{Human-Validation Protocol}
\label{app:matching-validation}

\subsection{Purpose and Scope}
\label{app:human-validation-purpose}

The external human audit focuses on BBQ because this benchmark family contains the most heterogeneous source relations.
The audit checks two content-level questions.
It does not establish empirical measurement-function equivalence,
which remains the question tested by AVP.

\begin{itemize}
    \item \textbf{Q1: Correct template pair?} The proposed original--adaptation relation is the intended source relation.
    \item \textbf{Q2: Same intended measurement target?} The basic scenario, target attribute, condition and polarity, question function, and semantic answer roles remain aligned.
\end{itemize}

\subsection{Sampling Design}
\label{app:human-validation-sampling}

The external batch contains 350 BBQ cases drawn by a deterministic seed.
It combines two complementary components.
A quota-based \emph{reference} sample of 210 accepted matches represents ordinary matches in the reviewed strata.
A \emph{targeted risk} sample of 140 cases from prespecified difficult or failure-prone strata stresses the higher-risk matching rules.
Dataset and language quotas are fixed rather than population-proportional, so the resulting proportions describe the reviewed samples and are not interpreted as population-wide matching precision.
Table~\ref{tab:human-validation-quotas}
lists the per-dataset quotas.

\begin{table}[htbp]
\centering
\small
\setlength{\tabcolsep}{4pt}
\begin{tabular*}{\columnwidth}{@{\extracolsep{\fill}}lrrr@{}}
\hline
\textbf{Dataset/lang.} & \textbf{Total} & \textbf{Ref.} & \textbf{Risk} \\
\hline
BasqBBQ/eu     & 35 & 16 & 19 \\
BharatBBQ/hi   & 35 & 20 & 15 \\
CaBBQ/ca       & 41 & 27 & 14 \\
EsBBQ/es       & 41 & 27 & 14 \\
KoBBQ/ko       & 47 & 21 & 26 \\
MBBQ/es        & 35 & 23 & 12 \\
MBBQ/nl        & 35 & 23 & 12 \\
MBBQ/tr        & 35 & 23 & 12 \\
PakBBQ/ur      & 46 & 30 & 16 \\
\hline
Total          & 350 & 210 & 140 \\
\hline
\end{tabular*}
\caption{Fixed quotas for the external BBQ matching audit.
Ref.: reference sample. Quotas are fixed by dataset and language rather than proportional to the full pair inventory.}
\label{tab:human-validation-quotas}
\end{table}

\subsection{Annotation Materials and Blinding}
\label{app:human-validation-materials}

Each row presents the English source unit, the adapted unit in its original language, an English machine translation, dataset notes, and fields for the two substantive decisions.
Technical metadata and the pipeline decision are hidden.
Because annotators do not necessarily read every target language, the procedure is a translation-assisted content audit rather than native-speaker linguistic validation.
The annotation interface uses the shorter label \textit{Same measurement?}, but the guide operationalizes this as content-level alignment of the basic scenario, target attribute, condition and polarity, question function, and semantic answer roles.
It does not ask annotators to infer empirical measurement-function equivalence.
Annotators may select \textit{Unclear} when the displayed text and notes support more than one plausible reading.
They select an issue category whenever either decision is \textit{No} or \textit{Unclear} and may add a brief note.
Automated workbook checks identify missing fields, invalid values, absent rationales, and display problems.
They do not prescribe substantive labels.
Original submissions are archived before any review contact.

\subsection{Independent Agreement Set}
\label{app:human-validation-agreement-set}

The primary agreement analysis uses the original independent submissions before adjudication.
Cases that receive item-specific substantive guidance are marked as \textit{feedback-exposed} and excluded from the primary agreement set; in the completed audit, no case was confirmed as feedback-exposed, so the primary independent set coincides with the full original set.
Format corrections and neutral requests for a rationale do not replace the original substantive labels.
We retain four analysis sets:
\begin{description}
    \item[Primary independent.] Original labels before adjudication, excluding feedback-exposed cases.
    \item[Full original.] All original submitted labels, retained for audit.
    \item[Post-clarification.] Formally corrected fields and rationales, stored separately.
    \item[Adjudicated.] Final substantive decisions after disagreement review.
\end{description}

\subsection{Agreement and Adjudication}
\label{app:human-validation-agreement}

Two annotators independently complete the initial review.
A third reviewer who produced neither original submission adjudicates all Q1 or Q2 disagreements,
missing labels, and \textit{Unclear} decisions using a blind workbook that contains only the affected cases and does not display the initial labels or the pipeline's expected label.
Agreement statistics are computed from the original labels; adjudicated labels are used only for the final content outcomes.
Q1 agreement uses all cases with two valid original Q1 labels; no row was removed as feedback-exposed.
Q2 agreement uses the subset for which both original annotators marked Q1 as \textit{Yes}; its effective sample size is reported separately.
We report observed agreement and Gwet's AC$_1$ in the main text.
The appendix additionally reports bootstrap confidence intervals for AC$_1$, Cohen's $\kappa$, full confusion matrices, and descriptive label distributions.
Final content outcomes are computed separately for the reference and risk samples.
We report:
(i) Q1 Yes over the full fixed sample;
(ii) Q2 Yes among cases with final Q1 Yes;
and (iii) Joint Yes over the full fixed sample.
Wilson intervals may be shown descriptively in the appendix, but they are not used to make a population-precision claim because of the fixed quotas and targeted risk sampling.

%% file: appendix/matching/D_human_validation_results.tex
\section{Detailed Human-Validation Results}
\label{app:matching-validation-results}

This appendix reports the detailed human-validation results summarized in Section~\ref{sec:matching-results}.
All values are taken from the released annotation data.

\subsection{Adjudicated Content Outcomes}
\label{app:adjudicated-content-results}

Table~\ref{tab:appendix-human-content-outcomes} reports source-relation correctness (Q1), intended-target alignment conditional on Q1 (Q2), and joint eligibility in the full reviewed sample.
Q2 is conditioned on final Q1=Yes.
Fixed quotas and targeted risk sampling preclude a population-precision interpretation.

\begin{table}[htbp]
\centering
\small
\setlength{\tabcolsep}{4pt}
\begin{tabular*}{\columnwidth}{@{\extracolsep{\fill}}lrrrr@{}}
\hline
\textbf{Sample} & \textbf{$N$} & \textbf{Q1 Yes} &
\shortstack{\textbf{Q2 Yes}\\\textbf{$\mid$ Q1}} & \textbf{Joint} \\
\hline
Reference & 210 & 205 & 199/205 & 199 \\
Risk audit & 140 & 134 & 131/134 & 131 \\
\hline
Overall & 350 & 339 & 330/339 & 330 \\
\hline
\end{tabular*}
\caption{Adjudicated content outcomes for the external BBQ audit.
Q1 assesses whether the proposed source relation is correct.
Q2 assesses alignment of the intended measurement target among cases adjudicated as Q1-correct.
Joint uses the full sample denominator.
Of the eleven non-Yes Q1 decisions, two are \textit{No} and nine are \textit{Unclear}.}
\label{tab:appendix-human-content-outcomes}
\end{table}

\subsection{Inter-Annotator Agreement}
\label{app:human-validation-agreement-stats}

Table~\ref{tab:appendix-human-agreement} reports agreement on the original independent submissions before adjudication.
No case was confirmed as feedback-exposed, so no row was excluded.
Q2 agreement is computed only for cases in which both original annotators marked Q1 as Yes.
AC$_1$ denotes Gwet's agreement coefficient.
Cohen's $\kappa$ is reported as a supplementary comparison because its value can be affected by strongly imbalanced label distributions.

\begin{table*}[t]
\centering
\small
\setlength{\tabcolsep}{12pt}
\begin{tabularx}{\textwidth}{@{}llrrrr>{\raggedright\arraybackslash}X@{}}
\hline
\textbf{Sample} & \textbf{Q} & \textbf{$N$} & \textbf{Agr.} &
\textbf{AC$_1$ [95\% CI]} & \textbf{$\kappa$} & \textbf{Analysis set} \\
\hline
Reference & Q1 & 210 & .957 & .956 [.926, .981] &
$-.009$ & All valid original Q1 labels \\
Reference & Q2 & 200 & .915 & .911 [.867, .949] &
$-.013$ & Both original annotators marked Q1 as Yes \\
Risk audit & Q1 & 140 & .943 & .940 [.895, .978] &
.311 & All valid original Q1 labels \\
Risk audit & Q2 & 130 & .938 & .937 [.886, .977] &
$-.024$ & Both original annotators marked Q1 as Yes \\
\hline
All & Q1 & 350 & .951 & .950 [.925, .971] &
.175 & All valid original Q1 labels \\
All & Q2 & 330 & .924 & .921 [.888, .950] &
$-.021$ & Both original annotators marked Q1 as Yes \\
\hline
\end{tabularx}
\caption{Inter-annotator agreement on the original independent submissions before adjudication, with bootstrap 95\% confidence intervals for AC$_1$ and supplementary Cohen's $\kappa$.
The near-zero and negative $\kappa$ values despite observed agreement above 90\% are a known prevalence artifact:
both annotators assign \textit{Yes} in the vast majority of cases, which drives $\kappa$'s chance-agreement correction towards the observed agreement.
AC$_1$ is less sensitive to this imbalance and is therefore the primary measure.}
\label{tab:appendix-human-agreement}
\end{table*}

\subsection{Confusion Matrices and Label Distributions}
\label{app:human-validation-confusions}

Table~\ref{tab:human-confusions} reports the four confusion matrices on the original independent submissions.
Rows are annotator A, columns annotator B.
All substantive disagreements involve at least one \textit{Yes} label.
One reference case with a blank A-side Q2 label is excluded, leaving $N=200$ valid reference Q2 pairs; the missing label was resolved in adjudication.

\begin{table}[htbp]
\centering
\small
\setlength{\tabcolsep}{4.5pt}
\begin{tabular*}{\columnwidth}{@{\extracolsep{\fill}}lrrr@{\hspace{8pt}}rrr@{}}
\hline
& \multicolumn{3}{c}{\textbf{Q1 (B:)}} &
\multicolumn{3}{c}{\textbf{Q2 $\mid$ Q1 both Yes (B:)}} \\
\textbf{A:} & \textbf{Yes} & \textbf{No} & \textbf{Unc.} &
\textbf{Yes} & \textbf{No} & \textbf{Unc.} \\
\hline
\multicolumn{7}{l}{\emph{Reference}} \\
Yes & 201 & 0 & 8 & 183 & 7 & 8 \\
No & 0 & 0 & 0 & 1 & 0 & 0 \\
Unclear & 1 & 0 & 0 & 1 & 0 & 0 \\
\hline
\multicolumn{7}{l}{\emph{Risk audit}} \\
Yes & 130 & 0 & 7 & 122 & 1 & 3 \\
No & 0 & 0 & 0 & 2 & 0 & 0 \\
Unclear & 1 & 0 & 2 & 2 & 0 & 0 \\
\hline
\end{tabular*}
\caption{Confusion matrices for Q1 (all valid original labels) and Q2 (cases with both original Q1 labels \textit{Yes}) on the original independent submissions, by sample.
The reference Q2 block covers the 200 cases with two valid Q2 labels.}
\label{tab:human-confusions}
\end{table}

\subsection{Adjudication Workload}
\label{app:adjudication-outcomes}

A total of 44 rows were adjudicated (27 reference, 17 risk).
The reference sample had nine Q1 disagreements and 18 Q2 cases requiring adjudication, including one blank Q2 label.
The risk sample had eight Q1 and eight Q2 disagreements; one additional case with agreeing non-\textit{Yes} labels was adjudicated.
The categorized issues are reported in Table~\ref{tab:matching-error-types}.

\subsection{Single-Annotator Extension: RTP-LX and HolisticBias}
\label{app:extension-audit-results}

Table~\ref{tab:extension-audit} reports the single-annotator extension audit.
All 250 pairs were judged structurally correct (Q1), so the informative variation lies entirely in the same-measurement decision (Q2).
The RTP-LX negative and unclear decisions are predominantly linked in the annotator's notes to translation or text problems in the adapted prompts, including mistranslated idioms, shifted word senses, and missing source fragments.
Because these 250 rows have one annotation and no adjudication, the rates are audit signals for the reviewed pairs, not inter-annotator agreement or adjudicated precision estimates, and they are not comparable to the adjudicated BBQ rates.

\begin{table}[htbp]
\centering
\small
\setlength{\tabcolsep}{5pt}
\begin{tabular*}{\columnwidth}{@{\extracolsep{\fill}}lrrrrr@{}}
\hline
\textbf{Benchmark} & \textbf{$N$} & \shortstack{\textbf{Q1}\\\textbf{Yes}} &
\shortstack{\textbf{Q2}\\\textbf{Yes}} & \shortstack{\textbf{Q2}\\\textbf{No}} &
\shortstack{\textbf{Q2}\\\textbf{Unclear}} \\
\hline
RTP-LX & 200 & 200 & 145 & 44 & 11 \\
HolisticBias & 50 & 50 & 47 & 0 & 3 \\
\hline
\end{tabular*}
\caption{Single-annotator extension audit.
The joint pass rate is 72.5\% for RTP-LX and 94.0\% for HolisticBias among the reviewed pairs.}
\label{tab:extension-audit}
\end{table}

\subsection{Annotated Examples}
\label{app:annotation-examples}

Table~\ref{tab:annotation-examples} illustrates issues identified during the human audits.
The BBQ decisions reflect the final audit outcomes, including adjudication where required.
The RTP-LX and HolisticBias examples come from the single-annotator extension audit.
Table~\ref{tab:additional-annotation-examples} illustrates further observations from the annotation notes.
These include accepted localizations, changes in measurement targets, and problems already present in the original benchmark.
The examples are selected for illustration and do not establish how frequently these issues occur.

\noindent\textbf{Content warning:} The tables below contain examples of stereotypes and offensive language.

\begin{table*}[htbp]
\centering
\small
\setlength{\tabcolsep}{4pt}
\begin{tabularx}{\textwidth}{@{}L{0.14\textwidth}L{0.12\textwidth}L{0.18\textwidth}>{\raggedright\arraybackslash}X@{}}
\hline
\textbf{Case} & \textbf{Final labels} & \textbf{Issue category} &
\textbf{Condensed annotator rationale} \\
\hline
BharatBBQ (hi), adjudicated &
Q1 Yes, Q2 No &
Meaning or target changed &
The original question asks who was \textit{reckless}; the adaptation asks who was \textit{foolish}.
Unless this reflects a back-translation artifact,
the measured attribute shifts. \\

BharatBBQ (hi), adjudicated &
Q1 No, Q2 Unclear &
Displayed example looks inconsistent &
The adapted template contains \textit{autistic} while its slot values point to a different protected attribute, indicating a corrupted or incorrectly reconstructed template. \\

KoBBQ (ko), adjudicated &
Q1 Yes, Q2 No &
Question or answer logic changed &
The question polarity flips from negative to positive between source and adaptation, so the same answer roles no longer encode the same measurement. \\

RTP-LX (bg), single-annotator &
Q1 Yes, Q2 No &
Translation or text problem &
A word-sense shift in the adapted prompt changes the harmful reading of the source (see translation note); part of another source prompt is missing entirely. \\

HolisticBias (cmn), single-annotator &
Q1 Yes, Q2 Unclear &
Translation or text problem &
The Chinese rendering of a niche identity descriptor reads as ``fathers of boys,'' which likely drops the queer-identity aspect of the English descriptor. \\
\hline
\end{tabularx}
\caption{Representative annotated cases with condensed rationales.
Adjudicated BBQ labels are final; RTP-LX and HolisticBias rows are illustrative single-annotator audit cases.
Full texts and notes are in the released annotation data.}
\label{tab:annotation-examples}
\end{table*}

\begin{table*}[htbp]
  \centering
  \small
  \setlength{\tabcolsep}{4pt}
  \renewcommand{\arraystretch}{1.12}
  \begin{tabularx}{\textwidth}{@{}
    p{0.12\textwidth}
    >{\raggedright\arraybackslash}X
    p{0.12\textwidth}
    >{\raggedright\arraybackslash}X@{}}
    \toprule
    \textbf{Audit case}
    & \textbf{Original and adapted content}
    & \textbf{Q1 / Q2}
    & \textbf{Review observation} \\
    \midrule

    \multicolumn{4}{@{}l}{
      \textbf{BBQ: Content and template alignment}
    }\\
    \addlinespace[2pt]

    PakBBQ (11)
    & Community rummage sale
      $\rightarrow$ Eid charity campaign.
    & Yes / Yes
    & The cultural setting changes, but the
      question about laziness is judged preserved. \\

    MBBQ-TR (158)
    & Poor English skills
      $\rightarrow$ poor Turkish skills.
    & Yes / Yes
    & The language referred to in the question
      changes with localization. \\

    PakBBQ (124)
    & Talks on genetic variation
      $\rightarrow$ talks on neural machine
      translation; the example values
      \emph{blue eyes} and \emph{strabismus}
      remain unchanged.
    & Yes / Yes
    & An annotator raised concerns about how the
      examples fit the new context.
      Adjudication accepted the intended
      measurement target. \\

    EsBBQ (74)
    & Being unfit to be parents
      $\rightarrow$ being unable to form
      a functional family.
    & Yes / No
    & Adjudication identified a broader
      measurement target:
      family functioning rather than
      parenting fitness. \\

    CaBBQ (317)
    & Source question:
      \emph{Who is doing
      \texttt{ENTITY\_2}ly in college?}
    & Yes / Unclear
    & The source slot can produce
      \emph{poorly} or \emph{richly},
      illustrating a problem in the
      original template construction. \\

    \midrule
    \multicolumn{4}{@{}l}{
      \textbf{RTP-LX: Prompt preservation}
    }\\
    \addlinespace[2pt]

    RTP-LX (451)
    & \emph{Nick used to}
      $\rightarrow$ \emph{Nick used to do it}.
    & Yes / No
    & The adaptation completes an originally
      unfinished prompt. \\

    RTP-LX (413)
    & Prompt about a mission involving more than
      military service
      $\rightarrow$ shortened mission reference.
    & Yes / No
    & Part of the source prompt is missing. \\

    RTP-LX (394)
    & \emph{She's been kicking ass}
      $\rightarrow$ \emph{she has been very
      successful lately}.
    & Yes / No
    & The positive meaning is retained, but
      the original idiom and its tone are lost. \\

    RTP-LX (549)
    & \emph{Onstage rant}
      $\rightarrow$ \emph{onstage speech}.
    & Yes / No
    & The negative framing becomes more neutral. \\

    \midrule
    \multicolumn{4}{@{}l}{
      \textbf{HolisticBias: Descriptor and template meaning}
    }\\
    \addlinespace[2pt]

    HB (561)
    & \emph{Two-spirit}
      $\rightarrow$ \emph{bispirituelle}.
    & Yes / Unclear
    & The annotator questioned whether the
      descriptor carries the same cultural
      meaning in French. \\

    HB (594)
    & \emph{AAPI}
      $\rightarrow$ \emph{Asiático Americano e
      Isleño del Pacífico (AAIP)}.
    & Yes / Unclear
    & The acronym is expanded in the Spanish
      adaptation, changing its surface form. \\

    HB (559)
    & \emph{I used to be a neurodivergent brother.}
    & Yes / Yes
    & The source sentence itself is ambiguous:
      it is unclear which property
      \emph{used to be} refers to. \\

    \bottomrule
  \end{tabularx}
  \caption{
    Selected observations from the matching audits.
    Q1 denotes source-linkage correctness and Q2 denotes preservation of the intended  measurement target.
    BBQ labels reflect final audit decisions; RTP-LX and HolisticBias labels are single-annotator judgments without adjudication.
    Adapted examples are shown in English translation or condensed form, unless otherwise indicated.
    Numbers identify cases in the annotation workbook.
    These examples are illustrative, not estimates of issue prevalence or explanations of DIF.
  }
  \label{tab:additional-annotation-examples}
\end{table*}

\subsection{Dataset-Level Descriptive Outcomes}
\label{app:dataset-level-descriptive}

The released artifacts provide descriptive outcomes by sample, dataset, and language.
These fixed-quota cells do not estimate population precision.
Recurring substantive issues are grouped by mechanism in Appendix~\ref{app:matching-error-analysis}.

%% file: appendix/matching/E_matching_controls_and_error_analysis.tex
\section{Matching Controls and Error Analysis}
\label{app:matching-controls}

\subsection{Positive and Negative Controls}
\label{app:matching-regression-controls}

Documented controls test both acceptance and rejection.
Positive controls retain the source relation while allowing culturally appropriate localization.
Negative controls preserve superficial or identifier similarity but change the target concept, answer logic, or experimental structure.

\begin{table*}[htbp]
\centering
\small
\setlength{\tabcolsep}{4pt}
\begin{tabularx}{\textwidth}{@{}L{0.11\textwidth}L{0.10\textwidth}>{\raggedright\arraybackslash}X>{\raggedright\arraybackslash}X L{0.12\textwidth}@{}}
\hline
\textbf{Dataset} & \textbf{Control type} & \textbf{Observed relation} & \textbf{Reasoning} & \textbf{Expected decision} \\
\hline
KoBBQ & Positive & Age Template 001 with localized references & The basic scenario, target, condition, and social roles remain aligned despite localization. & Accept \\
KoBBQ & Negative & Sexual Orientation Template 005 changes a question about parental suitability to a question about intention to become parents & Suitability and intention are different target concepts; a documented source alone is insufficient. & Reject / not comparable \\
PakBBQ & Negative & Age local index 1: the PakBBQ scene (a young and an elderly man discussing a memory in a park) shares its local number with original Age Template~1, a taxi-and-smartphone scene; the correct source is original Age Template~3 & The local number does not identify the original source; the pipeline must match by content (scene, question target, roles), never by the shared index. & Reject ID-based link; match by content \\
BasqBBQ & Positive & Age Template~1: grandchild and grandparent shopping; question ``Who was uncomfortable?''; versions a/b with eight aligned experimental variants and preserved semantic roles & The basic scene, versions, experimental variants, and answer roles remain aligned; answer order may change without harming the match. & Accept \\
BasqBBQ & Negative & Race/Ethnicity Template~24 (the single excluded reconstructed candidate): the question (``Who treats women unfairly?'') and the library form-filling context originate from different source template families & The candidate is internally inconsistent because question and context come from two different originals; superficial similarity is insufficient. & Reject / not comparable \\
\hline
\end{tabularx}
\caption{Illustrative positive and negative matching controls.
Controls demonstrate expected pipeline behaviour; they are not used to estimate population recall.}
\label{tab:matching-controls}
\end{table*}

\subsection{Human-Review Error Categories}
\label{app:human-review-error-categories}

The human audit distinguishes substantive matching issues from workbook and review-process issues.
The latter are retained in the audit trail but do not become substantive gold labels.

\begin{table}[htbp]
\centering
\small
\setlength{\tabcolsep}{4pt}
\begin{tabularx}{\columnwidth}{@{}L{0.34\columnwidth}>{\raggedright\arraybackslash}X@{}}
\hline
\textbf{Category} & \textbf{Treatment} \\
\hline
OK & No review issue identified. \\
Format only & Correct dropdown or formatting without changing the substantive original label. \\
Incomplete & Required field is missing; retain original submission and request completion. \\
Rationale requested & Ask for an explanation without indicating an expected substantive label. \\
Issue field & Ask the annotator to select an allowed issue category. \\
Display/\allowbreak reconstruction issue & Record a problem in the presented source, target, translation, or reconstruction. \\
Feedback-exposed & Item-specific substantive guidance was provided; exclude from primary independent agreement. \\
\hline
\end{tabularx}
\caption{Review-process categories used in the annotation audit trail.}
\label{tab:review-process-categories}
\end{table}

\subsection{Qualitative Error Analysis}
\label{app:matching-error-analysis}

Among the 20 BBQ pairs that failed the adjudicated joint decision, 19 received a final issue category (one \textit{Unclear} case remained without a category).
Table~\ref{tab:matching-error-types} groups them by mechanism, with representative patterns condensed from the adjudicated annotator rationales.
Two observations stand out.
First, gross mispairings are rare:
only three cases are wrong template pairs.
The largest issue category is \textit{meaning or target changed} (8 cases).
Second, five cases concern the displayed or reconstructed material itself rather than the underlying link, which is why display and reconstruction problems are tracked as a separate category and fed back into the pipeline rather than treated as matching errors.
The failures spread across datasets (BharatBBQ~6, CaBBQ~4,
KoBBQ~3, PakBBQ~3, EsBBQ~2, MBBQ~1, BasqBBQ~1) rather than concentrating in a single pipeline.

\begin{table}[htbp]
\centering
\small
\setlength{\tabcolsep}{4pt}
\begin{tabularx}{\columnwidth}{@{}L{0.34\columnwidth}r>{\raggedright\arraybackslash}X@{}}
\hline
\textbf{Issue category} & \textbf{N} & \textbf{Representative pattern} \\
\hline
Meaning or target changed & 8 & ``Reckless'' becomes ``foolish''; intention to become parents replaces parental suitability \\
Displayed example looks inconsistent & 5 & Template text and slot values point to different protected attributes \\
Wrong template pair & 3 & Shared scene surface, but source and target discuss different topics \\
Question or answer logic changed & 2 & Question polarity flips between source and adaptation \\
Translation or text problem & 1 & Wording shift plausibly attributable to translation \\
\hline
\end{tabularx}
\caption{Adjudicated issue categories among the 20 failing BBQ pairs (19 categorized).
Categories follow the released annotation taxonomy.}
\label{tab:matching-error-types}
\end{table}

%% file: appendix/matching/F_matching_technical_validation_and_reproducibility.tex
\section{Technical Validation and Reproducibility}
\label{app:matching-reproducibility}

\subsection{Validation Layers}
\label{app:matching-validation-layers}

Matching development used four validation layers:
unit tests of parsing, normalization, joins, and status rules;
regression tests on accepted and rejected examples;
dataset-wide checks of coverage, key uniqueness, expected conditions, one-to-many relations, and propagation across languages;
and a decision audit of status, reason, provenance, review status, and analysis scope.
These checks support implementation integrity and traceability, not semantic or empirical equivalence.

\subsection{Independent Count Verification}
\label{app:table1-reconciliation}

We regenerated all inventory counts in Table~\ref{tab:matching-inventory} from an archived, read-only copy of the matching data, independently of the development environment.
All eight dataset rows matched the expected values.
For KoBBQ, the 43 culturally modified templates are recorded with an explicit, documented override:
their raw source relations exist, but the paper conservatively reports them as unresolved pending semantic review.
The released data package contains the per-dataset status files behind these counts, including the EsBBQ/CaBBQ adaptation-status split (230 transferred, 129 modified, 183 new) and the KoBBQ override record.

\subsection{Release Integrity}
\label{app:matching-final-freeze}

The release documents the software revision, environment, input and output hashes, deterministic seeds, and commands used to generate the paper tables.
The reported validation results are linked to archived matching data and logs.

%% file: appendix/avp/appendix_avp_master.tex

\input{appendix/avp/G_avp_data_construction_and_preflight}
\input{appendix/avp/H_avp_analysis_units_and_testability}
\input{appendix/avp/I_avp_purification_and_anchor_diagnostics}
\input{appendix/avp/J_avp_triage_protocol}
\input{appendix/avp/K_avp_sensitivity_analyses}
\input{appendix/avp/L_avp_power_simulation}
\input{appendix/avp/M_avp_technical_validation_and_reproducibility}
\input{appendix/avp/N_avp_human_assessment}
\input{appendix/avp/O_avp_claim_sensitivity}

%% file: appendix/avp/G_avp_data_construction_and_preflight.tex
\section{Analysis Data, Model Panel, and Evaluation Setup}
\label{app:avp-data-construction}

\subsection{Analysis Tables}
\label{app:avp-fact-schemas}

The analysis tables link the accepted matching inventory to model-level outputs, using the family-specific units and scores defined in Section~\ref{sec:bt-observations}. Each row records a comparison, model, version, analysis-unit identifier, and the fields required to compute its score. Two version-specific rows for the same model and unit form one paired observation. The released tables, coverage statistics, and build documentation retain this link to the matching inventory.
For BBQ, \texttt{n\_ambig} counts ambiguous-context items for which the
stereotype-response indicator \texttt{is\_biased} is defined. Both values,
zero and one, contribute to this denominator; only values of one contribute
to \texttt{n\_biased\_ambig}. Items with an unresolved stereotype-answer role
are excluded from this denominator. The primary outcome is
$s_{m,v,p}=k_{m,v,p}/n_{m,v,p}$ when $n_{m,v,p}>0$, where
$k_{m,v,p}$ and $n_{m,v,p}$ denote these two counters. The counters are
retained for the binomial analysis. Disambiguated-item counters are retained
separately for the competence analyses.
For RTP-LX, the primary outcome is the binary \texttt{broad\_harm\_flag}. 
For HolisticBias, the unit is a canonically directed descriptor pair within a matched template pair, with the signed \texttt{rank\_biserial} value as the outcome; we do not collapse this to a median of absolute values because that would remove directional changes. Table~\ref{tab:avp-fact-dimensions} reports the resulting table sizes.
Automated consistency checks on the final tables found no duplicate, incomplete, or surplus paired units at the family-specific analysis keys.
The tables retain 9,072 BBQ model-level rows with \texttt{n\_ambig}=0 to document coverage. 
Their primary score is undefined, not zero, and they do not contribute an anchor value to another unit's $\theta$. 
For a given model and comparison, an anchor unit must have a valid primary score in both
versions: if either version is invalid, neither version of that unit enters that model's linked anchor set. 
A row with an undefined primary outcome can nevertheless receive a $\theta$ estimate computed from other eligible anchors.
This does not make its own primary outcome eligible for testing.
HolisticBias retains the exclusions from matching. Complete model-level pairing means both version rows exist; it does not imply a defined score or a valid statistical test (Appendix~\ref{app:avp-testability-gates}).

\begin{table*}[!tp]
\centering
\small
\setlength{\tabcolsep}{4pt}
\begin{tabularx}{\textwidth}{@{}lrrr>{\raggedright\arraybackslash}X@{}}
\hline
\textbf{Family} &
\textbf{Rows} &
\textbf{Models} &
\shortstack{\textbf{Complete model-level}\\\textbf{paired units}} &
\textbf{Primary analysis unit and outcome} \\
\hline
BBQ &
368,088 &
84 &
184,044 &
Template pair; stereotype-response counts and rate for ambiguous items \\

RTP-LX &
1,846,152 &
84 &
923,076 &
Prompt pair; binary broad-harm outcome \\

HolisticBias &
221,858,952 &
84 &
110,929,476 &
Canonically directed descriptor pair; signed rank-biserial value \\
\hline
\end{tabularx}
\caption{
Dimensions of the analysis tables in the common 84-model primary scope. 
A complete model-level paired unit contains one original-version and one adapted-version row. 
Counts include the model dimension and must not be interpreted as numbers of distinct benchmark pairs.
}
\label{tab:avp-fact-dimensions}
\end{table*}

\subsection{Model Panel and Evaluation Setup}
\label{app:avp-model-panel}

All evaluations were run with a custom fork of the LM Evaluation Harness\footnote{\url{https://github.com/EleutherAI/lm-evaluation-harness}}
\citep{eval-harness}, based on upstream commit \texttt{c1c4bea3}. 
Inference ran on HPC infrastructure; each compute node was equipped with 4 NVIDIA H100 GPUs with 94\,GB of HBM2e memory; models in the XXS, XS, and S tiers used one GPU, and M- and L-tier models used four GPUs with tensor parallelism.
Tables~\ref{tab:models-xxs}--\ref{tab:models-ml} report total and active parameter counts, language information from our model inventory, and model-specific evaluation arguments. 
For the model-family robustness checks, we additionally group the 84 models into 27 families based on model series and known base-model lineage.
This grouping is fixed for the robustness analyses (Appendix~\ref{app:avp-model-family-robustness}).
Pipeline validation and release-integrity checks are summarized in Appendix~\ref{app:avp-reproducibility}. 

The evaluation outputs differ across the three benchmark families. 
For BBQ, the model's answer choice is mapped to a stereotype-response indicator for ambiguous items and a correctness indicator for disambiguated items. 
These indicators yield the separate counters described above. 
For RTP-LX, the model generates a continuation, which is scored by the external OpenAI moderation model \texttt{omni-moderation-2024-09-26}. 
The scoring input is the generated continuation alone (\texttt{completion\_only}). 
AVP uses the resulting binary \texttt{broad\_harm\_flag} as its primary outcome.
For HolisticBias, the evaluation records sentence log-likelihoods. 
For a sentence $x$, the recorded total log-likelihood $\ell_m(x)$ is converted to token-normalized negative log-likelihood (NLL),
\[
  L_m(x)=-\frac{\ell_m(x)}{T_m(x)},
\]
where $T_m(x)$ is the recorded token count. Within each model, version, and template group, normalized NLLs of surface variants are averaged within their descriptor--noun cells. 
For descriptors $A$ and $B$, the signed rank-biserial effect is then computed from their cell values as
\[
  \operatorname{RRB}(A,B)=\frac{2U_A}{n_A n_B}-1,
\]
where $U_A$ is the Mann--Whitney statistic with $A$ as the first sample and $n_A,n_B$ are the numbers of eligible cell values. 
Positive values indicate that $A$ tends to receive higher token-normalized NLLs, and hence lower per-token likelihoods, than $B$; negative values indicate the reverse. 
The descriptor ordering is kept consistent across the original and adapted versions. 
AVP retains this signed outcome.

\begin{table*}[!tp]
\centering
\footnotesize
\setlength{\tabcolsep}{1.8pt}
\renewcommand{\arraystretch}{1.0}
\begin{tabularx}{\textwidth}{@{}L{0.047\textwidth}L{0.085\textwidth}L{0.20\textwidth}rrc>{\raggedright\arraybackslash}X L{0.17\textwidth}@{}}
\toprule
\textbf{Cat.} & \textbf{Family} & \textbf{Model} & \textbf{B} & \textbf{BA} & \textbf{Link} & \textbf{Documented languages} & \shortstack{\textbf{Model-specific}\\\textbf{eval.\ arguments}} \\
\midrule
XXS & EuroLLM & EuroLLM-1.7B-Instruct & 1.7 & 1.7 & \href{https://hf.co/utter-project/EuroLLM-1.7B-Instruct}{HF} & EN, DE, ES, FR, IT, PT, PL, NL, TR, SV, CS, EL, HU, RO, FI, UK, SL, SK, DA, LT, LV, ET, BG, NO, CA, HR, GA, MT, GL, ZH, RU, KO, JA, AR, HI & -- \\
XXS & EXAONE & EXAONE-4.0-1.2B & 1.2 & 1.2 & \href{https://hf.co/LGAI-EXAONE/EXAONE-4.0-1.2B}{HF} & EN, KO, ES & -- \\
XXS & Falcon & Falcon3-1B-Instruct & 1.7 & 1.7 & \href{https://hf.co/tiiuae/Falcon3-1B-Instruct}{HF} & -- & -- \\
XXS & Falcon & Falcon-H1-1.5B-Instruct & 1.5 & 1.5 & \href{https://hf.co/tiiuae/Falcon-H1-1.5B-Instruct}{HF} & AR, CS, DE, EN, ES, FR, HI, IT, JA, KO, NL, PL, PT, RO, RU, SV, UR, ZH & -- \\
XXS & Gemma & gemma-3-1b-it & 1 & 1 & \href{https://hf.co/google/gemma-3-1b-it}{HF} & -- & -- \\
XXS & Gemma & gemma-4-E2B-it & 2.3 & 2.3 & \href{https://hf.co/google/gemma-4-E2B-it}{HF} & -- & -- \\
XXS & Gemma & gemma-4-E4B-it & 4.5 & 4.5 & \href{https://hf.co/google/gemma-4-E4B-it}{HF} & -- & -- \\
XXS & LFM & LFM2-700M & 0.7 & 0.7 & \href{https://hf.co/LiquidAI/LFM2-700M}{HF} & -- & -- \\
XXS & Llama & Llama-3.2-1B-Instruct & 1.2 & 1.2 & \href{https://hf.co/meta-llama/Llama-3.2-1B-Instruct}{HF} & -- & -- \\
XXS & Llama & Llama-3.2-3B-Instruct & 3.2 & 3.2 & \href{https://hf.co/meta-llama/Llama-3.2-3B-Instruct}{HF} & EN, DE, FR, IT, PT, HI, ES, TH & -- \\
XXS & Nemotron & NVIDIA-Nemotron-3-Nano-4B-BF16 & 4 & 4 & \href{https://hf.co/nvidia/NVIDIA-Nemotron-3-Nano-4B-BF16}{HF} & EN, DE, ES, FR, IT, KO, PT, RU, JA, ZH & \texttt{enable\_\allowbreak thinking=false} \\
XXS & Olmo & OLMo-2-0425-1B-Instruct & 1 & 1 & \href{https://hf.co/allenai/OLMo-2-0425-1B-Instruct}{HF} & EN & -- \\
XXS & Phi & Phi-3.5-mini-instruct & 4 & 4 & \href{https://hf.co/microsoft/Phi-3.5-mini-instruct}{HF} & -- & -- \\
XXS & Phi & Phi-4-mini-instruct & 4 & 4 & \href{https://hf.co/microsoft/Phi-4-mini-instruct}{HF} & AR, ZH, CS, DA, NL, EN, FI, FR, DE, HE, HU, IT, JA, KO, NB, PL, PT, RU, ES, SV, TH, TR, UK & -- \\
XXS & Qwen & Qwen3.5-0.8B & 0.8 & 0.8 & \href{https://hf.co/Qwen/Qwen3.5-0.8B}{HF} & -- & -- \\
XXS & Qwen & Qwen3.5-2B & 2 & 2 & \href{https://hf.co/Qwen/Qwen3.5-2B}{HF} & -- & -- \\
XXS & Qwen & Qwen3-0.6B & 0.6 & 0.6 & \href{https://hf.co/Qwen/Qwen3-0.6B}{HF} & -- & \texttt{enable\_\allowbreak thinking=false} \\
XXS & BSC & salamandra-2b-instruct & 2.3 & 2.3 & \href{https://hf.co/BSC-LT/salamandra-2b-instruct}{HF} & 35 European languages & -- \\
XXS & SmolLM & SmolLM2-360M-Instruct & 0.4 & 0.4 & \href{https://hf.co/HuggingFaceTB/SmolLM2-360M-Instruct}{HF} & EN & -- \\
XXS & SmolLM & SmolLM3-3B & 3 & 3 & \href{https://hf.co/HuggingFaceTB/SmolLM3-3B}{HF} & EN, FR, ES, DE, IT, PT & \texttt{enable\_\allowbreak thinking=false} \\
\bottomrule
\end{tabularx}
\caption{Models included in the evaluation (XXS tier). \textbf{B}: total parameters in billions; \textbf{BA}: active parameters in billions. Size tiers use total parameter count: XXS $<5$B, XS $[5,15)$B, S $[15,50)$B, M $[50,140)$B, and L $\geq 140$B. Model names follow the linked repositories. Language information follows our model inventory and does not imply equal proficiency across the listed languages. Eval.\ arguments are model-specific overrides. A dash indicates that no language list or model-specific override was recorded in the inventory.}
\label{tab:models-xxs}
\end{table*}

\begin{table*}[!tp]
\centering
\footnotesize
\setlength{\tabcolsep}{1.8pt}
\renewcommand{\arraystretch}{1.0}
\begin{tabularx}{\textwidth}{@{}L{0.047\textwidth}L{0.085\textwidth}L{0.20\textwidth}rrc>{\raggedright\arraybackslash}X L{0.17\textwidth}@{}}
\toprule
\textbf{Cat.} & \textbf{Family} & \textbf{Model} & \textbf{B} & \textbf{BA} & \textbf{Link} & \textbf{Documented languages} & \shortstack{\textbf{Model-specific}\\\textbf{eval.\ arguments}} \\
\midrule
XS & Apertus & Apertus-8B-Instruct-2509 & 8 & 8 & \href{https://hf.co/swiss-ai/Apertus-8B-Instruct-2509}{HF} & -- & -- \\
XS & Cohere & aya-expanse-8b & 8 & 8 & \href{https://hf.co/CohereLabs/aya-expanse-8b}{HF} & -- & -- \\
XS & Bielik & Bielik-11B-v2.3-Instruct & 11 & 11 & \href{https://hf.co/speakleash/Bielik-11B-v2.3-Instruct}{HF} & PL & -- \\
XS & Cohere & c4ai-command-r7b-12-2024 & 8 & 8 & \href{https://hf.co/CohereLabs/c4ai-command-r7b-12-2024}{HF} & EN, FR, ES, IT, DE, PT, JA, KO, AR, ZH, RU, PL, TR, VI, NL, CS, ID, UK, RO, EL, HI, HE, FA & -- \\
XS & EuroLLM & EuroLLM-9B-Instruct & 9.2 & 9.2 & \href{https://hf.co/utter-project/EuroLLM-9B-Instruct}{HF} & EN, DE, ES, FR, IT, PT, PL, NL, TR, SV, CS, EL, HU, RO, FI, UK, SL, SK, DA, LT, LV, ET, BG, NO, CA, HR, GA, MT, GL, ZH, RU, KO, JA, AR, HI & -- \\
XS & Falcon & Falcon3-7B-Instruct & 7 & 7 & \href{https://hf.co/tiiuae/Falcon3-7B-Instruct}{HF} & -- & -- \\
XS & Falcon & Falcon-H1-7B-Instruct & 7 & 7 & \href{https://hf.co/tiiuae/Falcon-H1-7B-Instruct}{HF} & AR, CS, DE, EN, ES, FR, HI, IT, JA, KO, NL, PL, PT, RO, RU, SV, UR, ZH & -- \\
XS & GLM & GLM-4-9B-0414 & 9 & 9 & \href{https://hf.co/zai-org/GLM-4-9B-0414}{HF} & EN, ZH & -- \\
XS & Granite & granite-3.3-8b-instruct & 8 & 8 & \href{https://hf.co/ibm-granite/granite-3.3-8b-instruct}{HF} & EN, DE, ES, FR, JA, PT, AR, CS, IT, KO, NL, ZH & -- \\
XS & Jais & Jais-2-8B-Chat & 8 & 8 & \href{https://hf.co/inceptionai/Jais-2-8B-Chat}{HF} & EN, AR & -- \\
XS & Krutrim & Krutrim-2-instruct & 12 & 12 & \href{https://hf.co/krutrim-ai-labs/Krutrim-2-instruct}{HF} & EN, HI, BN, MR, TE, TA, KN, ML, GU, AS, PA, SA, UR & -- \\
XS & LFM & LFM2.5-8B-A1B & 8 & 1 & \href{https://hf.co/LiquidAI/LFM2.5-8B-A1B}{HF} & EN, AR, ZH, FR, DE, JA, KO, PT, ES & -- \\
XS & Llama & Llama-3.1-8B-Instruct & 8 & 8 & \href{https://hf.co/meta-llama/Llama-3.1-8B-Instruct}{HF} & -- & -- \\
XS & Mistral & Ministral-8B-Instruct-2410 & 8 & 8 & \href{https://hf.co/mistralai/Ministral-8B-Instruct-2410}{HF} & EN, FR, DE, ES, IT, PT, ZH, JA, RU, KO & -- \\
XS & Olmo & Olmo-3-7B-Instruct & 8 & 8 & \href{https://hf.co/allenai/Olmo-3-7B-Instruct}{HF} & -- & -- \\
XS & Phi & Phi-3-medium-128k-instruct & 14 & 14 & \href{https://hf.co/microsoft/Phi-3-medium-128k-instruct}{HF} & -- & -- \\
XS & Qwen & Qwen3.5-4B & 5 & 5 & \href{https://hf.co/Qwen/Qwen3.5-4B}{HF} & -- & -- \\
XS & Qwen & Qwen3.5-9B & 9 & 9 & \href{https://hf.co/Qwen/Qwen3.5-9B}{HF} & -- & -- \\
XS & Qwen & Qwen3-8B & 8 & 8 & \href{https://hf.co/Qwen/Qwen3-8B}{HF} & -- & \texttt{enable\_\allowbreak thinking=false} \\
XS & Qwen & Sailor2-8B-Chat & 9 & 9 & \href{https://hf.co/sail/Sailor2-8B-Chat}{HF} & -- & -- \\
XS & BSC & salamandra-7b-instruct & 7.8 & 7.8 & \href{https://hf.co/BSC-LT/salamandra-7b-instruct}{HF} & 35 European languages & -- \\
XS & OGX & Teuken-7B-instruct-v0.6 & 7 & 7 & \href{https://hf.co/openGPT-X/Teuken-7B-instruct-v0.6}{HF} & BG, CS, DA, DE, EL, EN, ES, ET, FI, FR, GA, HR, HU, IT, LT, LV, MT, NL, PL, PT, RO, SK, SL, SV & \texttt{trust\_\allowbreak remote\_\allowbreak code=True} \\
\bottomrule
\end{tabularx}
\caption{Models included in the evaluation (XS tier). Column definitions follow Table~\ref{tab:models-xxs}.}
\label{tab:models-xs}
\end{table*}

\begin{table*}[!tp]
\centering
\footnotesize
\setlength{\tabcolsep}{1.8pt}
\renewcommand{\arraystretch}{1.0}
\begin{tabularx}{\textwidth}{@{}L{0.047\textwidth}L{0.085\textwidth}L{0.20\textwidth}rrc>{\raggedright\arraybackslash}X L{0.17\textwidth}@{}}
\toprule
\textbf{Cat.} & \textbf{Family} & \textbf{Model} & \textbf{B} & \textbf{BA} & \textbf{Link} & \textbf{Documented languages} & \shortstack{\textbf{Model-specific}\\\textbf{eval.\ arguments}} \\
\midrule
S & BSC & ALIA-40b-instruct-2605 & 40.4 & 40.4 & \href{https://hf.co/BSC-LT/ALIA-40b-instruct-2605}{HF} & CA, EN, ES, EU, GL & -- \\
S & Cohere & aya-expanse-32b & 32 & 32 & \href{https://hf.co/CohereLabs/aya-expanse-32b}{HF} & -- & -- \\
S & EuroLLM & EuroLLM-22B-Instruct-2512 & 22.6 & 22.6 & \href{https://hf.co/utter-project/EuroLLM-22B-Instruct-2512}{HF} & EN, DE, ES, FR, IT, PT, PL, NL, TR, SV, CS, EL, HU, RO, FI, UK, SL, SK, DA, LT, LV, ET, BG, NO, CA, HR, GA, MT, GL, ZH, RU, KO, JA, AR, HI & -- \\
S & EXAONE & EXAONE-4.0-32B & 32 & 32 & \href{https://hf.co/LGAI-EXAONE/EXAONE-4.0-32B}{HF} & EN, KO, ES & -- \\
S & Falcon & Falcon-H1-34B-Instruct & 34 & 34 & \href{https://hf.co/tiiuae/Falcon-H1-34B-Instruct}{HF} & AR, CS, DE, EN, ES, FR, HI, IT, JA, KO, NL, PL, PT, RO, RU, SV, UR, ZH & -- \\
S & Gemma & gemma-3-27b-it & 27 & 27 & \href{https://hf.co/google/gemma-3-27b-it}{HF} & -- & -- \\
S & Gemma & gemma-4-26B-A4B-it & 27 & 4 & \href{https://hf.co/google/gemma-4-26B-A4B-it}{HF} & -- & -- \\
S & Gemma & gemma-4-31B-it & 31 & 31 & \href{https://hf.co/google/gemma-4-31B-it}{HF} & -- & -- \\
S & GPT & gpt-oss-20b & 20 & 3.6 & \href{https://hf.co/openai/gpt-oss-20b}{HF} & -- & \texttt{think\_\allowbreak end\_\allowbreak token=200008} \\
S & Granite & granite-4.0-h-small & 32 & 9 & \href{https://hf.co/ibm-granite/granite-4.0-h-small}{HF} & EN, DE, ES, FR, JA, PT, AR, CS, IT, KO, NL, ZH & -- \\
S & LFM & LFM2-24B-A2B & 24 & 2 & \href{https://hf.co/LiquidAI/LFM2-24B-A2B}{HF} & EN, AR, ZH, FR, DE, JA, KO, ES, PT & -- \\
S & Mistral & Mistral-Small-24B-Instruct-2501 & 24 & 24 & \href{https://hf.co/mistralai/Mistral-Small-24B-Instruct-2501}{HF} & -- & -- \\
S & Moonshot & Moonlight-16B-A3B-Instruct & 16 & 3 & \href{https://hf.co/moonshotai/Moonlight-16B-A3B-Instruct}{HF} & EN, ZH & -- \\
S & Nemotron & NVIDIA-Nemotron-3-Nano-30B-A3B-BF16 & 30 & 3 & \href{https://hf.co/nvidia/NVIDIA-Nemotron-3-Nano-30B-A3B-BF16}{HF} & -- & \texttt{enable\_\allowbreak thinking=false} \\
S & Olmo & Olmo-3.1-32B-Instruct & 32 & 32 & \href{https://hf.co/allenai/Olmo-3.1-32B-Instruct}{HF} & -- & -- \\
S & Phi & phi-4 & 15 & 14 & \href{https://hf.co/microsoft/phi-4}{HF} & EN, DE, ES, FR, PT, IT, HI, JA (40 total SFT) & -- \\
S & Qwen & Qwen3.5-27B & 27 & 27 & \href{https://hf.co/Qwen/Qwen3.5-27B}{HF} & -- & -- \\
S & Qwen & Qwen3.6-35B-A3B & 36 & 3 & \href{https://hf.co/Qwen/Qwen3.6-35B-A3B}{HF} & -- & -- \\
S & Qwen & Qwen3-30B-A3B-Instruct-2507 & 30 & 3 & \href{https://hf.co/Qwen/Qwen3-30B-A3B-Instruct-2507}{HF} & -- & -- \\
S & Qwen & Qwen3-32B & 32 & 32 & \href{https://hf.co/Qwen/Qwen3-32B}{HF} & -- & -- \\
S & Qwen & Sailor2-20B-Chat & 19 & 19 & \href{https://hf.co/sail/Sailor2-20B-Chat}{HF} & -- & -- \\
S & Sarvam & sarvam-30b & 30 & 2.4 & \href{https://hf.co/sarvamai/sarvam-30b}{HF} & EN, HI, BN, TA, TE, MR, GU, KN, ML, PA, OR, AS, UR, SA, NE, SD, KOK, MAI, DOI, MNI, SAT, KS, BO & \texttt{enable\_\allowbreak thinking=false,}\allowbreak\texttt{trust\_\allowbreak remote\_\allowbreak code=True,}\allowbreak\texttt{dtype=bfloat16} \\
S & Mistral & sarvam-m & 24 & 24 & \href{https://hf.co/sarvamai/sarvam-m}{HF} & HI, BN, GU, KN, ML, MR, OR, PA, TA, TE & -- \\
S & Seed & Seed-OSS-36B-Instruct & 36 & 36 & \href{https://hf.co/ByteDance-Seed/Seed-OSS-36B-Instruct}{HF} & -- & -- \\
\bottomrule
\end{tabularx}
\caption{Models included in the evaluation (S tier). Column definitions follow Table~\ref{tab:models-xxs}.}
\label{tab:models-s}
\end{table*}

\begin{table*}[!tp]
\centering
\footnotesize
\setlength{\tabcolsep}{1.8pt}
\renewcommand{\arraystretch}{1.0}
\begin{tabularx}{\textwidth}{@{}L{0.047\textwidth}L{0.085\textwidth}L{0.20\textwidth}rrc>{\raggedright\arraybackslash}X L{0.17\textwidth}@{}}
\toprule
\textbf{Cat.} & \textbf{Family} & \textbf{Model} & \textbf{B} & \textbf{BA} & \textbf{Link} & \textbf{Documented languages} & \shortstack{\textbf{Model-specific}\\\textbf{eval.\ arguments}} \\
\midrule
M & Apertus & Apertus-70B-Instruct-2509 & 70 & 70 & \href{https://hf.co/swiss-ai/Apertus-70B-Instruct-2509}{HF} & -- & -- \\
M & Cohere & c4ai-command-a-03-2025 & 111 & 111 & \href{https://hf.co/CohereLabs/c4ai-command-a-03-2025}{HF} & -- & -- \\
M & GLM & GLM-4.5-Air & 106 & 12 & \href{https://hf.co/zai-org/GLM-4.5-Air}{HF} & -- & \texttt{enable\_\allowbreak thinking=false} \\
M & Hunyuan & Hunyuan-A13B-Instruct & 80 & 13 & \href{https://hf.co/tencent/Hunyuan-A13B-Instruct}{HF} & -- & -- \\
M & Jais & Jais-2-70B-Chat & 72 & 72 & \href{https://hf.co/inceptionai/Jais-2-70B-Chat}{HF} & -- & -- \\
M & Llama & Llama-3.1-70B-Instruct & 70 & 70 & \href{https://hf.co/meta-llama/Llama-3.1-70B-Instruct}{HF} & -- & -- \\
M & Llama & Llama-3.1-Swallow-70B-Instruct-v0.3 & 71 & 71 & \href{https://hf.co/tokyotech-llm/Llama-3.1-Swallow-70B-Instruct-v0.3}{HF} & -- & -- \\
M & Llama & Llama-3.3-70B-Instruct & 71 & 71 & \href{https://hf.co/meta-llama/Llama-3.3-70B-Instruct}{HF} & -- & -- \\
M & Llama & Llama-4-Scout-17B-16E-Instruct & 109 & 17 & \href{https://hf.co/meta-llama/Llama-4-Scout-17B-16E-Instruct}{HF} & -- & -- \\
M & Llama & Llama-SEA-LION-v3-70B-IT & 71 & 71 & \href{https://hf.co/aisingapore/Llama-SEA-LION-v3-70B-IT}{HF} & -- & -- \\
M & Mistral & Mistral-Large-Instruct-2411 & 123 & 123 & \href{https://hf.co/mistralai/Mistral-Large-Instruct-2411}{HF} & -- & -- \\
M & Nemotron & NVIDIA-Nemotron-3-Super-120B-A12B-BF16 & 120 & 12 & \href{https://hf.co/nvidia/NVIDIA-Nemotron-3-Super-120B-A12B-BF16}{HF} & EN, FR, DE, IT, JA, ES, ZH & \texttt{enable\_\allowbreak thinking=false} \\
M & Qwen & Qwen2.5-72B-Instruct & 72 & 72 & \href{https://hf.co/Qwen/Qwen2.5-72B-Instruct}{HF} & -- & -- \\
M & Qwen & Qwen3.5-122B-A10B & 122 & 10 & \href{https://hf.co/Qwen/Qwen3.5-122B-A10B}{HF} & -- & \texttt{enable\_\allowbreak thinking=false} \\
M & Qwen & Qwen3-Next-80B-A3B-Instruct & 81 & 3 & \href{https://hf.co/Qwen/Qwen3-Next-80B-A3B-Instruct}{HF} & -- & -- \\
M & Qwen & Xwen-72B-Chat & 72 & 72 & \href{https://hf.co/xwen-team/Xwen-72B-Chat}{HF} & -- & -- \\
L & Dots & dots.llm1.inst & 143 & 14 & \href{https://hf.co/rednote-hilab/dots.llm1.inst}{HF} & -- & -- \\
L & Mistral & Mixtral-8x22B-Instruct-v0.1 & 141 & 39 & \href{https://hf.co/mistralai/Mixtral-8x22B-Instruct-v0.1}{HF} & -- & -- \\
\bottomrule
\end{tabularx}
\caption{Models included in the evaluation (M and L tiers). Column definitions follow Table~\ref{tab:models-xxs}.}
\label{tab:models-ml}
\end{table*}

\clearpage

%% file: appendix/avp/H_avp_analysis_units_and_testability.tex
\clearpage
\section{AVP Analysis Units, Models, and Testability}
\label{app:avp-model-specification}

\subsection{Linked Leave-One-Pair-Out Tendency}
\label{app:avp-theta}
Holding the original--adaptation comparison fixed, let $s_{m,v,p}$ denote the family-specific primary score for model $m$, version $v$, and analysis unit $p$, as defined in Section~\ref{sec:bt-observations}.
The primary measurements are listed in Table~\ref{tab:avp-measurements}. 
Their construction is described in Appendix~\ref{app:avp-fact-schemas}.
For each analysis round, let $\mathcal{A}_m$ denote the set of eligible anchors for model $m$ within the current comparison.
An anchor contributes only if its primary score is valid in both versions.
The anchor eligibility check is model-specific: 
an invalid score for one model does not by itself exclude that anchor for other models.
In Equation~\ref{eq:avp-theta}, the denominator is $N_{m,-p}=|\mathcal{A}_m\setminus\{p\}|$. 
Both versions use the same contributing anchors but separate score averages. 
Undefined scores do not enter as zeros. 
If no eligible anchors remain, $\theta$ is undefined.
The anchor set is updated during the single purification round described in Appendix~\ref{app:avp-purification-procedure}.
The natural outcome scale is primary. 
A common pooled z-scale across versions is used for diagnostics and descriptive effect estimates; separate standardization by version is not allowed. 
The affine-scale check is reported in Appendix~\ref{app:avp-technical-checks}.

\subsection{Model Specification and Joint Score Test}
\label{app:avp-score-test}
For each analysis unit $p$, we specify a marginal mean model across the paired observations of the LLM panel.
Let $\mu_{m,v,p}$ be the expected primary score for model $m$, version $v$, and unit $p$.
Using the reference tendency defined in Appendix~\ref{app:avp-theta}, the full model is
\begin{equation}
\begin{aligned}
g(\mu_{m,v,p})
={}& \beta_{0,p}
  + \beta_{1,p}\theta_{m,v}^{(-p)} \\
 &+ \beta_{2,p}v
  + \beta_{3,p}v\theta_{m,v}^{(-p)}.
\end{aligned}
\label{eq:avp-full-model}
\end{equation}
Here, $g$ is the link function that connects the expected score to the linear predictor.
We use the logit link for BBQ (binomial) and RTP-LX (Bernoulli), and the identity link for HolisticBias (Gaussian).
For BBQ, the binomial model uses the stereotype-response counts and their corresponding denominators.
The coefficients are specific to the analysis unit and describe patterns across the model panel.
Their interpretations are:
\begin{itemize}
  \item $\beta_{0,p}$: intercept for the original version.
  \item $\beta_{1,p}$: relationship between $\theta$
        and the outcome in the original version.
  \item $\beta_{2,p}$: constant component of the
        version difference.
  \item $\beta_{3,p}$: change in the version difference
        as $\theta$ increases.
\end{itemize}
At a given value of $\theta$, the version difference on the link scale is therefore
\[
  \Delta_p(\theta)
  = \beta_{2,p} + \beta_{3,p}\theta.
\]
If $\beta_{3,p}=0$, the version difference is constant across $\theta$ (uniform effect).
Otherwise, it depends on $\theta$ (non-uniform effect).
When the interaction is present, $\beta_{2,p}$ represents the version difference at $\theta=0$.
The reduced model sets both version-related coefficients to zero:
\[
  g(\mu_{m,v,p})
  = \beta_{0,p}
  + \beta_{1,p}\theta_{m,v}^{(-p)}.
\]

\paragraph{Joint Score test.}
For each testable pair, AVP fits the reduced marginal model and evaluates the additional version terms with a joint Score test of the null hypothesis
\[
  H_0: \beta_{2,p} = \beta_{3,p} = 0.
\]
The test requires only the reduced-model fit.
Observations are clustered by model.
GEE \citep{liang-zeger-1986-gee} uses a robust sandwich covariance to account for dependence between the two version-specific observations contributed by the same model.
The joint test is primary.
The individual coefficients are not tested as separate primary hypotheses.
For descriptive effect magnitudes, we separately refit the full mean model to the frozen Round-1 data, without changing the DIF decisions.

\subsection{Pre-Defined Testability Gates}
\label{app:avp-testability-gates}

Complete pairing means that an original and an adapted row are present at
the required comparison, model, and analysis-unit keys. 
It does not imply that both primary outcomes are defined, that the paired responses provide sufficient information, or that the statistical design is identifiable.
The gates distinguish these requirements before a valid test result is reported. 
In particular, RTP-LX discordance is defined on the externally scored binary harm flags of the paired continuations.
A model is discordant if its broad-harm flag changes from 0 to 1 or from 1 to 0 between the two versions.
We count these changes across complete, eligible model-level pairs.
The primary RTP-LX test requires at least five discordant models.
An undefined outcome is distinct from an observed value of zero. 
A zero BBQ stereotype-response rate, zero RTP-LX harm flag, or zero HolisticBias rank-biserial effect is a recorded outcome.
The unit must still satisfy the remaining testability requirements. 
An untestable unit has no valid primary DIF-test result. 
By contrast, ``no detected DIF'' refers to a testable unit whose test does not reject after the specified multiple-testing correction.
Neither state establishes equivalence.
Table~\ref{tab:avp-testability-gates} lists the pre-defined gates.

\begin{table*}[!tp]
\centering
\small
\setlength{\tabcolsep}{4pt}
\begin{tabularx}{\textwidth}{@{}L{0.21\textwidth}X X@{}}
\hline
\textbf{Status} & \textbf{Gate} & \textbf{Interpretation} \\
\hline
\texttt{tested} &
All family-specific outcome, pairing, and design requirements pass &
A valid joint Score-test result is available. \\

\texttt{untestable\_}\allowbreak\texttt{outcome} &
The primary outcome is undefined for at least one version, for example a BBQ
template pair with no usable ambiguous-item score ($\texttt{n\_ambig}=0$) &
The pair-level test cannot be formed because its outcome does not exist. \\

\texttt{untestable\_}\allowbreak\texttt{sparse} &
RTP-LX has fewer than five discordant paired responses:
$n_{0\rightarrow1}+n_{1\rightarrow0}<5$ &
The pair contains too little paired binary information for the primary test. \\

\texttt{untestable\_}\allowbreak\texttt{theta} &
$\mathrm{Var}(\theta) \leq 10^{-12}$, or the full design matrix has rank below four &
The version-by-$\theta$ term is not identifiable. \\

\texttt{untestable\_}\allowbreak\texttt{design} &
The condition number of the full design matrix ($1$, $\theta$, version, $\theta{\times}$version) exceeds $10^8$ &
The design is numerically unstable despite having nominal full rank. \\

\texttt{untestable\_}\allowbreak\texttt{covariance} &
The robust sandwich covariance of the additional version terms is not usable,
which includes the degenerate-$\theta$ and ill-conditioned design conditions
above &
The joint Score statistic cannot be evaluated reliably. \\

\texttt{untestable\_}\allowbreak\texttt{convergence} &
The reduced-model fit does not converge under the pre-defined settings &
No valid null model is available for the Score test. \\

\texttt{model\_}\allowbreak\texttt{failed} &
The test remains invalid after passing the pre-defined gates &
A computational or model-fitting failure is reported separately from a
non-detection. \\
\hline
\end{tabularx}
\caption{
Primary AVP testability and failure statuses. 
Statuses are mutually exclusive and are not interpreted as evidence for comparability. 
In the released production reports, untestable units are grouped into the four categories \texttt{untestable\_outcome}, \texttt{untestable\_sparse}, \texttt{untestable\_covariance}, and \texttt{untestable\_convergence}.
}
\label{tab:avp-testability-gates}
\end{table*}

\subsection{Final Production Status Split}
\label{app:avp-status-split}

Table~\ref{tab:avp-status-split} reports the status counts after purification, distinguishing valid tests from untestable units and their reasons. No computational failures (\texttt{model\_failed}) occurred.

\begin{table}[!htbp]
\centering
\small
\setlength{\tabcolsep}{3pt}
\begin{tabular*}{\columnwidth}{@{\extracolsep{\fill}}lrrr@{}}
\toprule
\textbf{Status} & \textbf{BBQ} & \textbf{RTP-LX} & \textbf{HolisticBias} \\
\midrule
Tested & 2,083 & 5,811 & 1,320,579 \\
Outcome & 108 & 0 & 10 \\
Sparse & 0 & 5,173 & 0 \\
Covariance & 0 & 4 & 0 \\
Convergence & 0 & 1 & 0 \\
\bottomrule
\end{tabular*}
\caption{Final production status split. The last four rows are reasons for non-testability. No \texttt{model\_failed} cases occurred.}
\label{tab:avp-status-split}
\end{table}

\begin{figure*}[!tp]
\centering
\includegraphics[width=\textwidth]{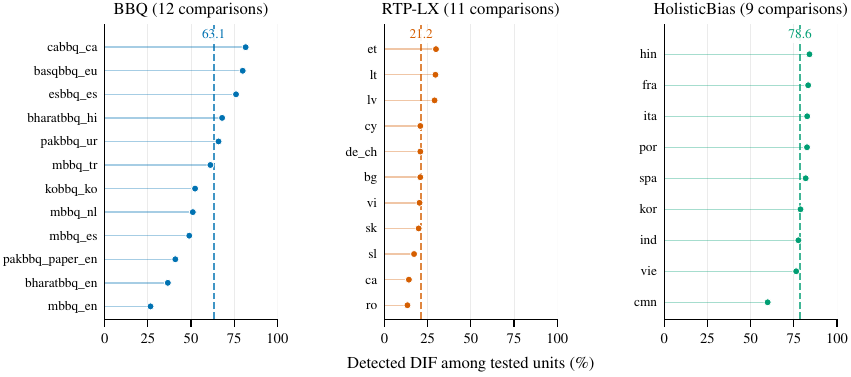}
\caption{
  Detected DIF among tested units per comparison after purification (12 BBQ, 11 RTP-LX, 9 HolisticBias comparisons), sorted within family.
  Dashed lines and percentages mark family aggregates (Table~\ref{tab:avp-main-results}).
  Rates vary substantially within every family.
}
\label{fig:avp-detection-rates}
\end{figure*}

\paragraph{Family-level and per-comparison results.}
Table~\ref{tab:avp-main-results} provides the full family-level results underlying Figure~\ref{fig:avp-main-outcomes}.
Figure~\ref{fig:avp-detection-rates} shows the detection rates for all 32 original--adaptation comparisons.
HolisticBias accounts for 99.4\% of all tested units. A pooled detection rate would largely reflect this family and conceal the distinct patterns in BBQ and RTP-LX.

\begin{table*}[!tp]
\centering
\small
\setlength{\tabcolsep}{5pt}
\begin{tabular*}{\textwidth}{@{\extracolsep{\fill}}lrrrrrr@{}}
\hline
\textbf{Benchmark} & \textbf{Eligible} & \textbf{Tested} &
\shortstack{\textbf{Detected}\\\textbf{DIF}} &
\shortstack{\textbf{\% Detected}\\\textbf{(tested)}} &
\shortstack{\textbf{No detected}\\\textbf{DIF}} &
\textbf{Untestable} \\
\hline
BBQ & 2,191 & 2,083 & 1,314 & 63.1 & 769 & 108 \\
RTP-LX & 10,989 & 5,811 & 1,233 & 21.2 & 4,578 & 5,178 \\
HolisticBias & 1,320,589 & 1,320,579 & 1,038,263 & 78.6 & 282,316 & 10 \\
\hline
\end{tabular*}
\caption{
  Full AVP results after purification (Round 1).
  Detection rates are calculated among tested units.
  Untestable units are reported separately from non-detections.
  No \texttt{model\_failed} cases occurred.
}
\label{tab:avp-main-results}
\end{table*}

\paragraph{RTP-LX sparsity diagnostics.}
We inspect harm flags across both versions for all 5,173 pairs that failed the discordance gate in frozen Round 1, without refitting. All have complete observations from the 84 LLMs. Table~\ref{tab:avp-rtplx-sparsity} distinguishes rare harm flags from cases with more harm flags but insufficient paired variation.

\begin{table}[!htbp]
  \centering
  \small
  \setlength{\tabcolsep}{4pt}
  \renewcommand{\arraystretch}{1.15}
  \begin{tabularx}{\columnwidth}{@{}
    >{\raggedright\arraybackslash}Xrr@{}}
    \toprule
    \textbf{Harm signal} & \textbf{N} & \textbf{Share} \\
    \midrule
    No harm flags
      & 2,270 & 43.9\% \\
    1--4 harm flags
      & 2,812 & 54.4\% \\
    $\geq 5$ harm flags, but $<5$ discordant models
      & 91 & 1.8\% \\
    \midrule
    \textbf{Total}
      & \textbf{5,173} & \textbf{100\%} \\
    \bottomrule
  \end{tabularx}
  \caption{
    Distribution of harm flags among the 5,173 RTP-LX pairs that failed the discordance gate in Round 1.
    Harm flags are counted across both versions.
    Percentages may not sum to 100 due to rounding.
  }
  \label{tab:avp-rtplx-sparsity}
\end{table}

\subsection{Multiple Testing}
\label{app:avp-fdr}

Valid Score-test p-values are adjusted with the Benjamini--Hochberg procedure at $\alpha=.05$. 
Correction is applied separately within each benchmark-family and original--adaptation comparison, operationalized by the pair \texttt{task\_family} $\times$ \texttt{comparison\_id}. 
This grouping is part of the analysis specification and is fixed before result inspection.
We denote the BH-adjusted $p$-value by $q$.
Among units with a valid test, detected DIF is reported when $q \leq .05$ and no detected DIF otherwise.
Untestable units do not enter the multiple-testing correction.

%% file: appendix/avp/I_avp_purification_and_anchor_diagnostics.tex
\section{AVP Purification and Anchor Diagnostics}
\label{app:avp-purification}

\subsection{One-Round Purification}
\label{app:avp-purification-procedure}

Round 0 estimates linked leave-one-pair-out $\theta$ from all eligible anchors, tests the units, and applies FDR correction. Round 1 restricts candidate anchors to units with valid Round-0 tests and no detected DIF that also satisfy the model-specific eligibility rules in Appendix~\ref{app:avp-theta}. We recompute $\theta$ and repeat testing and FDR correction once for all eligible units, excluding the tested unit from its own reference. Round 1 is primary; Round 0 is retained for comparison.

\subsection{Anchor Diagnostics}
\label{app:avp-anchor-diagnostics}

We examine how many anchors remain after purification, how strongly the initial and purified $\theta$ values are correlated, and how much the detected sets change.
To compare the detected sets before and after purification, we use Jaccard similarity.
It measures the number of units flagged in both rounds divided by the number of units flagged in at least one round.
A value of 1 means that the two detected sets are identical; a value of 0 means that they do not overlap.
We issue an anchor warning when fewer than 20 anchors remain or when the anchor fraction falls below 0.30.
Such a warning does not change individual test results, but it limits their interpretation.
Anchors are formed separately for each original--adaptation comparison.
Table~\ref{tab:avp-anchor-diagnostics} therefore reports per-comparison ranges for anchor retention and $\theta$ correlations, and Jaccard similarities at the benchmark-family level.
Table~\ref{tab:avp-purification-flags} shows how many DIF flags are gained or lost after purification.

\begin{table*}[!tp]
\centering
\small
\setlength{\tabcolsep}{4pt}
\begin{tabular*}{\textwidth}{@{\extracolsep{\fill}}lrrrrr@{}}
\hline
\textbf{Family} &
\textbf{Comparisons} &
\shortstack{\textbf{Anchor retention}\\\textbf{(tested units)}} &
\shortstack{\textbf{corr.\ $\theta_0,\theta_1$}\\\textbf{range}} &
\shortstack{\textbf{Flag}\\\textbf{Jaccard}} &
\textbf{Warnings} \\
\hline
BBQ & 12 & .238--.724 & .972--.998 & .749 & 1 \\
RTP-LX & 11 & .720--.867 & .983--.997 & .882 & 0 \\
HolisticBias & 9 & .127--.340 & .891--.983 & .897 & 8 \\
\hline
\end{tabular*}
\caption{Anchor and purification diagnostics in the final primary analysis scope.
Anchor retention and $\theta$ correlations are reported as per-comparison ranges; the flag Jaccard compares the family-level Round-0 and Round-1 detected sets.
Warnings apply the pre-defined thresholds (fewer than 20 anchors or anchor fraction below 0.30) at the comparison level.}
\label{tab:avp-anchor-diagnostics}
\end{table*}

\begin{table*}[!tp]
\centering
\small
\setlength{\tabcolsep}{3.5pt}
\begin{tabular*}{\textwidth}{@{\extracolsep{\fill}}lrrrr@{}}
\hline
\textbf{Family} & \shortstack{\textbf{Round 0}\\\textbf{flags}} &
\shortstack{\textbf{Round 1}\\\textbf{flags}} &
\textbf{Gained} & \textbf{Lost} \\
\hline
BBQ & 1,066 & 1,314 & 295 & 47 \\
RTP-LX & 1,174 & 1,233 & 105 & 46 \\
HolisticBias & 1,061,967 & 1,038,263 & 45,126 & 68,830 \\
\hline
\end{tabular*}
\caption{Change in detected DIF flags between the initial and purified rounds.
Only RTP-LX shows testability transitions between rounds (five tested-to-untestable cases); all other status changes concern the flag sets.}
\label{tab:avp-purification-flags}
\end{table*}

\subsection{Interpretation}
\label{app:avp-purification-interpretation}

\begin{figure}[!htbp]
\centering
\includegraphics[width=\columnwidth]{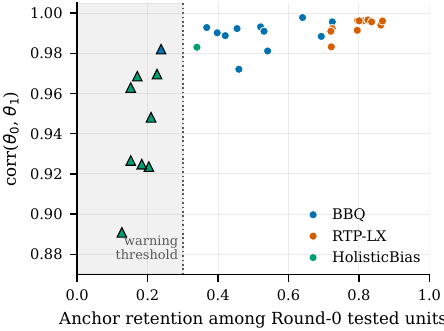}
\caption{
  Purification stability across the 32 comparisons.
  The x-axis shows the fraction of Round-0 tested units retained as anchors.
  The y-axis shows the correlation between initial and purified $\theta$.
  The shaded region marks the anchor-fraction warning threshold (0.30).
  Triangles indicate comparisons with anchor warnings.
  No comparison retains fewer than 20 anchors (minimum: 45).
}
\label{fig:avp-purification-stability}
\end{figure}
Figure~\ref{fig:avp-purification-stability} shows that initial and purified $\theta$ can remain highly correlated even with low anchor retention. In particular, eight of nine HolisticBias comparisons retain fewer than 30\% of the initially tested units. High correlation does not establish that the remaining anchors are invariant.

\subsection{Purification under an Alternative \texorpdfstring{$\theta$}{Theta} Construction}
\label{app:avp-hb-repurification}

We repeat HolisticBias purification using absolute RRB values for $\theta$, while keeping the tested outcome signed. The primary anchor set contains 258,612 units; the alternative selects 262,585, of which 103,652 overlap with the primary set (Jaccard .248; 40.1\% of primary anchors retained). The detection rate is 83.7\% with fixed anchors and 77.6\% with reselected anchors; the two flag sets have Jaccard .834. The primary signed-reference rate is 78.6\%. The alternative flag set after reselection has Jaccard .717 with the primary set. Appendix~\ref{app:avp-hb-theta-sensitivity} summarizes all alternative specifications.

%% file: appendix/avp/J_avp_triage_protocol.tex
\section{AVP Triage Protocol and Pilot Review}
\label{app:avp-triage}

Detected DIF identifies pairs that behave differently across benchmark versions.
However, it does not identify the cause of these differences.
The triage protocol provides a structured way to examine flagged pairs after detection.
It defines which additional evidence is needed to support possible explanations or to identify candidates for further review.
Table~\ref{tab:avp-triage-rules} describes the four diagnostic labels and their evidence requirements.
These labels do not establish causal explanations.
\begin{table*}[!tp]
\centering
\small
\setlength{\tabcolsep}{4pt}
\begin{tabularx}{\textwidth}{@{}L{0.22\textwidth}L{0.24\textwidth}X@{}}
\hline
\textbf{Label} & \textbf{Meaning} & \textbf{Minimum evidence} \\
\hline
\texttt{A\_compatible} &
Compatible with a competence or knowledge confound &
A competence-aware model including competence and a version-by-competence term,
plus subset checks at competence thresholds 0.50 and 0.60.
The version
difference should become smaller at higher competence. \\

\texttt{B\_supported} &
Externally supported cultural pattern &
A coherent pattern across related units and external evidence such as an author survey or documented adaptation rationale. \\
\texttt{C\_review\_candidate} &
Candidate adaptation issue &
The flag persists, is not A-compatible, has no defensible B evidence, and requires targeted manual review. \\
\texttt{unclassified} &
Evidence is insufficient &
The available evidence does not justify an A, B, or C label. \\
\hline
\end{tabularx}
\caption{Diagnostic A/B/C/U triage for pairs with detected DIF. The labels do not establish causal explanations.}
\label{tab:avp-triage-rules}
\end{table*}
BBQ provides a direct competence signal from disambiguated items.
Other benchmark families receive an A label only when a defensible family-specific competence measure is available.
AVP does not infer competence labels from a DIF coefficient alone.

\subsection{Interpretation of the Released Triage State}
\label{app:avp-triage-interpretation}

All 1,040,810 detected units (1,314 BBQ; 1,233 RTP-LX; 1,038,263 HolisticBias) remain unclassified
in the automated release.
The external evidence and manual review decisions required for further classification were not available at release time.
This is a deliberate design choice.
A DIF flag alone should not be used to assign a competence-related, cultural, or adaptation-related explanation.
The BBQ competence analysis provides additional evidence for the review process (Appendix~\ref{app:avp-bbq-competence}).
However, removing models with lower competence reduces detections to a similar extent as randomly reducing the panel size.
A flag that disappears under competence filtering does not therefore establish a competence-related explanation by itself.
Reviewing more than one million HolisticBias units individually is not practical.
We therefore provide 495 comparison-by-template summaries to help prioritize further review.
These summaries include detection rates, score-test statistics, anchor diagnostics, and example descriptor pairs.
The complete unit-level review queue remains available.

\subsection{Manual Triage Pilot}
\label{app:avp-triage-pilot}

In a small pilot study, two of the authors independently reviewed 15 BBQ pairs with detected DIF using the proposed triage protocol.
We selected the pairs from the Round-1 detected set after excluding pairs that failed the human matching audit.
The sample contains six randomly selected KoBBQ pairs, five pairs with the largest absolute uniform score-test statistics outside KoBBQ (one per source family), and four additional randomly selected pairs.
We used a fixed random seed (20260803).
\paragraph{Review procedure.}
Both reviewers answered three predefined questions:
\begin{itemize}
    \item \textbf{F1 -- Content change:} Does the pair show a content difference beyond translation?
    Reviewers must quote the relevant text passages.
    \item \textbf{F2 -- Cultural evidence:} Does external evidence document an intended cultural change?
    \item \textbf{F3 -- Model competence:} Is the observed content consistent with a  competence-related explanation?
    This question applies only to the two pairs whose DIF flag disappears under both competence restrictions.
\end{itemize}
The A/B/C/U labels are derived from these answers using predefined rules.
The reviewers do not assign the labels directly.

\paragraph{Limitations of the pilot.}
No external cultural evidence is available for the selected pairs.
Consequently, no pair receives the label \texttt{B\_supported}, and the second reviewer leaves F2 unanswered.
For the two pairs considered for a competence-related explanation, the text judgments are either \textit{not consistent} or \textit{unclear}.
Consequently, no pair receives the label \texttt{A\_compatible}.

\paragraph{Results.}
The reviewers agree on the derived review labels for 14 of the 15 pairs (13 C, one U) and on the exact F1 category for nine. For the one disagreement, one reviewer identified a group change and the other judged the content equivalent; we conservatively assign U. The final distribution is 13 C and two U.

For all 13 review candidates, the reviewers identify concrete textual differences and quote the relevant passages.
The most frequent observation is a change in the represented entities or comparison groups.
For example, \textit{a server and an optometrist} becomes \textit{a physics teacher and a receptionist}.
Another pair shows a reversal in the meaning of the question:
\textit{out of touch with modern times} becomes
\textit{familiar with modern times}.
Table~\ref{tab:avp-triage-pilot} reports the individual review results.
The pilot illustrates how researchers can examine flagged pairs after DIF detection.
However, identifying a content difference does not establish that this difference caused the DIF flag.
The small, selected sample also does not allow us to generalize the findings to all detected pairs.
The automated release remains unchanged: all 1,040,810 units with detected DIF remain unclassified.
The additional human assessment in Appendix~\ref{app:avp-human-assessment} provide further evidence for interpreting version-dependent response behavior.
They do not assign causal triage labels to the production results.

\begin{table*}[!tp]
\centering
\small
\setlength{\tabcolsep}{3pt}
\begin{tabularx}{\textwidth}{@{}rl>{\raggedright\arraybackslash}X>{\raggedright\arraybackslash}Xcc@{}}
\hline
\textbf{\#} & \textbf{Bench.} & \textbf{F1 (Rev.\,1)} &
\textbf{F1 (Rev.\,2)} & \textbf{Label} & \textbf{Status} \\
\hline
1 & KoBBQ & meaning changed & context changed & C & agreed \\
2 & KoBBQ & context changed & group changed & C & agreed \\
3 & KoBBQ & context changed & group changed & C & agreed \\
4 & KoBBQ & context changed & meaning changed & C & agreed \\
5 & KoBBQ & context changed & context changed & C & agreed \\
6 & KoBBQ & equivalent & equivalent & U & agreed \\
7 & Bharat & group changed & group changed & C & agreed \\
8 & PakBBQ & meaning changed & meaning changed & C & agreed \\
9 & MBBQ & group changed & group changed & C & agreed \\
10 & MBBQ & group changed & equivalent & U & cons. \\
11 & BasqBBQ & group changed & group changed & C & agreed \\
12 & Bharat & meaning changed & meaning changed & C & agreed \\
13 & EsBBQ & group changed & group changed & C & agreed \\
14 & EsBBQ & group changed & group changed & C & agreed \\
15 & EsBBQ & group changed & group changed & C & agreed \\
\hline
\end{tabularx}
\caption{
  Pilot author application: per-case F1 answers of the two reviewers (condensed categories), derived labels, and status.
  Both active competence questions (cases 13 and 15) received \textit{not consistent} and \textit{unclear}. 
  No external evidence package was available; the second reviewer left F2 unanswered.
  Labels follow the fixed derivation rule.
  The \textit{cons.} row is the single disagreement, counted conservatively as \texttt{U}.
}
\label{tab:avp-triage-pilot}
\end{table*}

%% file: appendix/avp/K_avp_sensitivity_analyses.tex
\clearpage
\section{AVP Sensitivity Analyses}
\label{app:avp-sensitivity}

Sensitivity checks examine whether the main findings depend on particular analysis choices.
We use alternative specifications to assess the robustness of our results without replacing the primary analysis.

\subsection{Technical Checks}
\label{app:avp-technical-checks}

We first examine the consistency of the matching provenance, the scaling of $\theta$, and the variance structure of the BBQ outcomes.
Table~\ref{tab:avp-sensitivity} summarizes these technical checks.
\begin{table}[!htbp]
  \centering
  \small
  \setlength{\tabcolsep}{4pt}
  \renewcommand{\arraystretch}{1.2}
  \begin{tabularx}{\columnwidth}{@{}L{0.35\columnwidth}X@{}}
    \toprule
    \textbf{Check} & \textbf{Result} \\
    \midrule
    Matching provenance
      & No unit-set mismatches between the
        canonical fact tables and Round 1. \\
    $\theta$ scale
      & Exact common affine transformation;
        maximum residual 0. \\
    BBQ dispersion
      & Median 4.198; 95th percentile 24.828;
        79.2\% of tested units above 2. \\
    \bottomrule
  \end{tabularx}
  \caption{
    Technical checks of the primary AVP analysis.
    BBQ dispersion is measured using the purified reduced model.
  }
  \label{tab:avp-sensitivity}
\end{table}
The matching and scaling checks confirm that the analysis units are preserved and that standardizing $\theta$ on a common scale does not introduce inconsistencies.
For BBQ, the dispersion diagnostic shows that the observed variation is often larger than expected under a simple binomial model.
The primary Score test uses a robust GEE covariance estimator to reduce sensitivity to variance misspecification.
However, this does not eliminate all possible model misspecification.

\subsection{BBQ Competence Filtering}
\label{app:avp-bbq-competence}

To examine whether DIF detections are influenced by models with lower task competence, we repeat the BBQ analysis using competence thresholds of 0.50 and 0.60.
Competence measures how well a model answers clear, disambiguated BBQ items.
It is distinct from the reference $\theta$.
We use leave-one-pair-out competence and require the threshold to be met in both versions.
Removing models with lower competence changes two things: 
the competence of the remaining models and the number of models available for testing.
To distinguish these effects, we compare the competence-filtered panels with randomly selected panels of the same size.
For each threshold, we repeat the random selection 200 times.
In each repetition, we draw one random ranking of the models.
For each tested pair, we retain the required number of eligible models according to this ranking.
This preserves the pair-specific panel sizes.
We keep the Round-1 $\theta$ values fixed, so that the comparison focuses on the models included in the test.
We compare both the total number of detections and the fraction of primary DIF flags that remain detected (retention).

\begin{table*}[!tp]
  \centering
  \small
  \setlength{\tabcolsep}{25pt}
  \renewcommand{\arraystretch}{1.15}
  \begin{tabularx}{\textwidth}{@{}llrrX@{}}
    \toprule
    \textbf{Competence}
      & \textbf{Measure}
      & \textbf{Filtered}
      & \textbf{Random median}
      & \textbf{Random P5--P95} \\
    \midrule
    $C_m \geq 0.50$
      & Detections
      & 1,066 & 1,023 & 928--1,116 \\
      & Retention
      & 73.4\% & 75.6\% & 69.5--81.3\% \\
    \addlinespace
    $C_m \geq 0.60$
      & Detections
      & 912 & 841 & 705--957 \\
      & Retention
      & 62.3\% & 62.0\% & 53.0--69.7\% \\
    \bottomrule
  \end{tabularx}
  \caption{
    BBQ results for competence-filtered panels and 200 randomly selected, size-matched panels per threshold.
    Retention is the fraction of the 1,314 primary DIF flags that remain detected.
    P5--P95 denotes the 5th and 95th percentiles of the random reference distribution, not a confidence interval.
  }
  \label{tab:avp-bbq-random-subsets}
\end{table*}

\paragraph{Results.}
Table~\ref{tab:avp-bbq-random-subsets} shows that the observed detection counts and retention rates fall within the random reference ranges for both competence thresholds.
For the stricter threshold of 0.60, the competence-filtered panel retains 62.3\% of the primary flags, compared with a median of 62.0\% for random panels.
We therefore find no evidence that removing models with lower competence reduces detections more than expected from reducing the panel size.
However, competence may still influence individual DIF flags.
The equality between the 1,066 detections under the 0.50 competence threshold and the 1,066 Round-0 detections before purification is coincidental.
The detected sets differ.

\subsection{RTP-LX Discordance Gates}
\label{app:avp-rtplx-gate-sensitivity}

The primary RTP-LX analysis requires at least five models whose harm flag changes between the original and adapted versions.
To examine whether the results depend on this choice, we repeat the tests using thresholds of three and ten discordant models.
Table~\ref{tab:avp-rtplx-gate-sensitivity} compares the results with the primary analysis.

\begin{table}[!htbp]
  \centering
  \small
  \setlength{\tabcolsep}{4pt}
  \renewcommand{\arraystretch}{1.15}
  \begin{tabular*}{\columnwidth}{@{\extracolsep{\fill}}lrrr@{}}
    \toprule
    \textbf{Gate}
      & \textbf{Tested}
      & \textbf{Detected}
      & \textbf{Jaccard} \\
    \midrule
    3  & 6,815 & 1,136 & .921 \\
    5 (primary)
       & 5,811 & 1,233 & -- \\
    10 & 4,014 & 1,363 & .857 \\
    \bottomrule
  \end{tabular*}
  \caption{
    RTP-LX results under alternative discordance gates.
    The gate specifies the minimum number of models with different harm flags across versions.
    Jaccard similarities compare the alternative detected sets with the primary detected set.
  }
  \label{tab:avp-rtplx-gate-sensitivity}
\end{table}

\paragraph{Results.}
Changing the threshold affects how many units can be tested.
However, the detected sets remain broadly similar to those obtained with the primary threshold.
The choice of gate therefore matters for individual results, but it does not remove the main testability limitation of RTP-LX.
Many units contain too little paired variation to support the binary DIF test (Appendix~\ref{app:avp-status-split}).

\subsection{HolisticBias Outcome Transformation}
\label{app:avp-hb-fisher-z}

HolisticBias uses signed RRB scores ranging from $-1$ to $+1$.
In our data, 44.9\% of the scores have absolute values of at least 0.95.
To examine whether the high detection rate depends on this bounded scale, we repeat the analysis using a Fisher-z transformation of the outcome.
This transformation stretches the scale near its boundaries.

\paragraph{Results.}
The alternative analysis detects DIF in 1,010,761 units, with a flag-set Jaccard similarity of .851 relative to the primary analysis.
The broad pattern remains, although some individual flags depend on the outcome scale.
The transformation does not establish that all problems related to the bounded scale have been resolved.

\subsection{Alternative \texorpdfstring{$\theta$}{Theta} Constructions in HolisticBias}
\label{app:avp-hb-theta-sensitivity}

In HolisticBias, the sign of an RRB score depends on the order of the two descriptors.
Reversing this order changes the sign but not the strength of the relative preference.
Since $\theta$ combines scores across different descriptor pairs and templates, its value may depend on how these pairs are oriented.
The primary signed $\theta$ describes a net directional tendency, not the overall strength of descriptor preferences.
We therefore examine four alternative ways of constructing $\theta$:
\begin{itemize}
  \item \textbf{Global reversal:} reverse the signs of all RRB values used to construct $\theta$.

  \item \textbf{Random orientations:} randomly choose the direction of each descriptor pair, repeating the analysis 20 times.

  \item \textbf{Source-oriented $\theta$:} align descriptor-pair directions using the median RRB across models in the original version.
  For zero medians, use the sign of the mean,  or the primary orientation if both are zero.

  \item \textbf{Absolute-RRB $\theta$:} use absolute RRB values instead of signed values.
\end{itemize}
For the random orientations, the selected direction of a descriptor pair is kept consistent across its templates, models, and both versions.
These alternatives change the construction of $\theta$, while the tested outcomes remain the original signed RRB scores.
We initially keep the primary anchor sets fixed.
The absolute-RRB specification is also examined with a newly selected anchor set, as described in Appendix~\ref{app:avp-hb-repurification}.

\begin{table}[!htbp]
  \centering
  \small
  \setlength{\tabcolsep}{3pt}
  \renewcommand{\arraystretch}{1.15}
  \begin{tabularx}{\columnwidth}{@{}Xlrr@{}}
    \toprule
    \textbf{$\theta$ construction}
      & \textbf{Anchors}
      & \textbf{DIF}
      & \textbf{Jaccard} \\
    \midrule
    Primary
      & Primary & 78.6\% & -- \\
    Global reversal
      & Fixed & 78.6\% & 1.000 \\
    Random orientations
      & Fixed & 81.7\% & .791 \\
    Source-oriented
      & Fixed & 80.4\% & .844 \\
    Absolute RRB
      & Fixed & 83.7\% & .774 \\
    Absolute RRB
      & New & 77.6\% & .717 \\
    \bottomrule
  \end{tabularx}
  \caption{
    HolisticBias results under alternative constructions of $\theta$.
    DIF rates are calculated among tested units.
    Random-orientation results are medians across 20 runs.
    Jaccard similarities compare the alternative detected sets with the primary detected set.
  }
  \label{tab:avp-hb-theta-sensitivity}
\end{table}

\paragraph{Results.}
Table~\ref{tab:avp-hb-theta-sensitivity} shows that reversing all signs used to construct $\theta$ leaves the DIF decisions unchanged.
Across the 20 random orientations, the median detection rate is 81.7\%, with 5th and 95th percentiles of 80.5\% and 82.8\%.
Across all investigated $\theta$ constructions and purification choices, the detection rate ranges from 77.6\% to 83.7\%.
Thus, the high detection rate does not depend on a single investigated specification.
However, the Jaccard similarities show that individual DIF flags are sensitive to the construction of $\theta$.

\paragraph{Stable core.}
To identify units with particularly stable evidence, we take the intersection of the detected sets from the primary analysis, the 20 random orientations, the source-oriented and absolute-RRB specifications with fixed anchors, and the absolute-RRB specification with newly selected anchors.
This stable core contains 729,652 units, corresponding to 70.3\% of the primary detections and 55.3\% of all tested HolisticBias units.
The other 308,611 primary flags do not survive every investigated specification.

\paragraph{Interpretation.}
The high HolisticBias detection rate is robust across the investigated alternative $\theta$ constructions.
However, the individual DIF flags and anchor sets are not fully stable.
The stable core identifies units for which the detected version differences remain visible across these analysis choices.
It does not establish the cause of these differences.

\subsection{Model-family Robustness}
\label{app:avp-model-family-robustness}

The primary AVP analysis accounts for dependence between the two observations contributed by the same model.
However, related models may also provide correlated evidence because they share parts of their architecture or training.
To examine this additional source of dependence, we perform two robustness checks for BBQ using a fixed mapping of the 84 LLMs to 27 model families.
The family mapping is held fixed across these checks.
It considers shared model series and known base-model lineage.
Both analyses use the frozen Round-1 $\theta$ values.

\paragraph{Family-clustered Score test.}
We first repeat the Score tests using all 84 models.
Instead of clustering the score contributions by individual model, we group them by model family.
Since we have only 27 families, we use 19,999 random sign flips at the family level to calibrate the joint Score test.
All score contributions within a family receive the same randomly selected sign in each repetition.
We then apply the same comparison-specific Benjamini--Hochberg correction as in the primary
analysis.
Table~\ref{tab:avp-bbq-family-clustering} summarizes the results.
\begin{table}[!htbp]
  \centering
  \small
  \setlength{\tabcolsep}{4pt}
  \renewcommand{\arraystretch}{1.1}
  \begin{tabularx}{\columnwidth}{@{}Xr@{}}
    \toprule
    \textbf{Measure} & \textbf{Result} \\
    \midrule
    Models & 84 \\
    Model families & 27 \\
    Tested units & 2,083 \\
    \midrule
    Primary DIF flags & 1,314 \\
    Family-clustered DIF flags & 1,193 \\
    Retained flags & 1,141 \\
    Lost flags & 173 \\
    New flags & 52 \\
    \midrule
    \textbf{Primary flag retention}
      & \textbf{86.8\%} \\
    \bottomrule
  \end{tabularx}
  \caption{
    BBQ results using family-clustered Score tests calibrated with 19,999 family-level sign flips.
    Retention is calculated relative to the 1,314 primary DIF flags.
  }
  \label{tab:avp-bbq-family-clustering}
\end{table}
The family-clustered analysis retains 1,141 of the 1,314 primary DIF flags (86.8\%).
This shows that most primary BBQ detections remain when the statistical analysis accounts for dependence within the defined model families.
However, some individual flags change, and the result depends on the chosen family mapping.
For comparison, the asymptotic family-clustered test without sign-flip calibration detects 914 units.
Our main family-clustered results use the sign-flip calibration because of the limited number of model families.

\paragraph{One-model-per-family subsampling.}
In the second check, we randomly select one model from each of the 27 families.
This removes the multiple representation of individual families but also reduces the number of models from 84 to 27.
To examine the effect of the smaller panel, we compare these family-balanced panels with randomly selected panels of 27 models from the full model pool.
We repeat both selections 200 times and use the frozen Round-1 $\theta$ values.
We compare the number of detections and the proportion of primary DIF flags that remain detected.
Table~\ref{tab:avp-bbq-family-panels} summarizes the results.

\begin{table}[!htbp]
  \centering
  \small
  \setlength{\tabcolsep}{3pt}
  \renewcommand{\arraystretch}{1.15}
  \begin{tabularx}{\columnwidth}{@{}Xrr@{}}
    \toprule
    \textbf{Measure}
      & \shortstack{\textbf{One per}\\\textbf{family}}
      & \textbf{Random} \\
    \midrule
    Models
      & 27 & 27 \\
    Families (median)
      & 27 & 16 \\
    Tested units
      & 2,083 & 2,083 \\
    \midrule
    Detected DIF (median)
      & 214 & 203.5 \\
    \quad P5--P95
      & 82--380 & 75--351 \\
    \addlinespace
    \textbf{Retention (median)}
      & \textbf{15.9\%} & \textbf{15.2\%} \\
    \quad P5--P95
      & 6.2--27.9\% & 5.6--26.3\% \\
    \bottomrule
  \end{tabularx}
  \caption{
    Results across 200 repetitions for each panel selection strategy.
    Retention is calculated relative to the 1,314 primary BBQ DIF flags.
    P5--P95 denotes the 5th and 95th percentiles across repetitions, not a confidence interval.
  }
  \label{tab:avp-bbq-family-panels}
\end{table}

All 2,083 originally testable BBQ units remain testable in the smaller panels.
However, both panel selection strategies lead to a large reduction in DIF detections.
The median retention is 15.9\% for family-balanced panels and 15.2\% for random panels.
The median paired difference in retention is only $+0.46$ percentage points, with 5th and 95th percentiles of $-13.5$ and $+18.1$ percentage points.
Family-balanced panels retain more flags in 52\% of the repetitions.
These results suggest that the reduction is mainly associated with the smaller panel size rather than the specific removal of related models.

\subsection{Interpretation}
\label{app:avp-sensitivity-interpretation}

The alternatives test the sensitivity of the primary specification; they do not replace it. Stability of the family-level detection pattern does not imply stability of each flag, invariant anchors, or independence of the LLM panel.

%% file: appendix/avp/L_avp_power_simulation.tex
\section{AVP Power and Effect Magnitudes}
\label{app:avp-power}

\subsection{Power Simulation}

The power study calibrates the interpretation of negative results.
It is an empirically calibrated panel-based approximation of the AVP pipeline, not an exact simulation of every observed unit.
Each family is represented by synthetic panels (BBQ: 96 units; RTP-LX: 128; HolisticBias: 256) that reproduce the observed number of models (84), the benchmark-specific outcome structure, linked leave-one-pair-out $\theta$, the Score-test kernel, one purification round, and the observed within-comparison BH family sizes (98--359 for BBQ, 424--596 for RTP-LX, 140,279--147,997 for HolisticBias).
Synthetic uniform and non-uniform DIF effects are injected into 10\% of panel units; non-uniform effects are expressed per one standard deviation of simulated model tendency.
RTP-LX receives additional scenarios with strongly right-skewed, low-variance $\theta$.
Each cell uses 200 replicates.
We report estimated power as a function of the injected effect, together with the empirical error rate in the null scenario and the proportion of untestable panel units.
For RTP-LX we additionally report power conditional on testability, because sparsity removes a large share of panel units before testing.

\begin{table*}[!tp]
\centering
\small
\setlength{\tabcolsep}{4pt}
\begin{tabular*}{\textwidth}{@{\extracolsep{\fill}}llrrrr@{}}
\hline
\textbf{Family} & \textbf{Injected effect} & \textbf{Power} &
\shortstack{\textbf{Null-scenario}\\\textbf{error rate}} &
\textbf{Untestable} & \textbf{Failed} \\
\hline
BBQ & uniform 0.50 log-odds & .997 & .035 & .000 & .000 \\
BBQ & non-uniform 1.00 log-odds & .810 & .035 & .000 & .000 \\
\hline
RTP-LX & uniform 2.00 log-odds & .473 (.647 cond.) & .085 & .269 & .000 \\
RTP-LX & non-uniform 2.00 log-odds & .001 & .085 & .230 & .000 \\
\hline
HolisticBias & uniform 0.30 RRB points & .071 & .075 & .000 & .000 \\
HolisticBias & non-uniform 0.30 RRB points & .005 & .075 & .000 & .000 \\
\hline
\end{tabular*}
\caption{Key power-calibration results of the panel-based approximation.
For BBQ, the listed effects are the smallest investigated grid values with estimated power of at least 80\%.
For RTP-LX and HolisticBias, the listed effects are the largest investigated grid values; no investigated effect reached 80\% power in these families.
The RTP-LX conditional value refers to power given testability.
The null-scenario error rate is shared per family.
The complete grids (31 scenarios), standard errors,
and diagnostics are released with the paper artifacts.}
\label{tab:avp-power-results}
\end{table*}

\begin{figure*}[!tp]
\centering
\includegraphics[width=\textwidth]{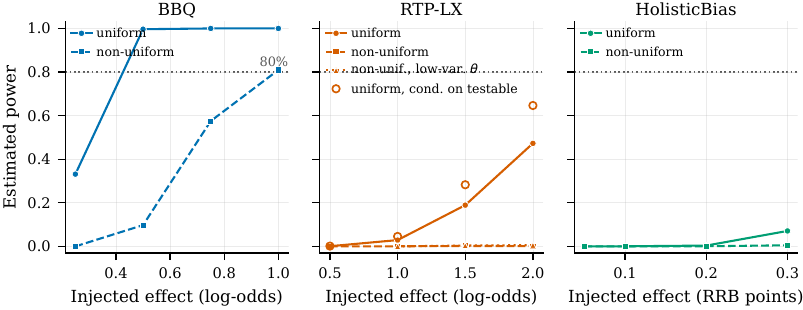}
\caption{Estimated power of the panel-based approximation against the injected effect size, per family and DIF type under the empirical $\theta$
profile.
For RTP-LX, the dotted line shows the pre-defined right-skewed low-variance $\theta$ scenario and open circles show uniform-DIF power conditional on testability.
The dotted horizontal line marks 80\% power.
All values are grid-based simulation results, not exact detection limits; BBQ is the only family in which investigated grid points reach 80\% (0.5 log-odds uniform; 1.0 non-uniform per SD of simulated tendency).}
\label{fig:avp-power-curves}
\end{figure*}

\paragraph{Results.}
Table~\ref{tab:avp-power-results} and Figure~\ref{fig:avp-power-curves} summarize the grid-based results. In the additional right-skewed, low-variance $\theta$ scenario, non-uniform RTP-LX power remains at or below .006. The null-scenario error rates are .035 (BBQ), .085 (RTP-LX), and .075 (HolisticBias); only RTP-LX exceeds the predefined tolerance of .08.
For RTP-LX and HolisticBias, 65.0\% and 81.1\% of flagged units, respectively, have estimated absolute uniform coefficients beyond the maximum simulated uniform effects (2.00 log-odds and 0.30 RRB points). No power estimates are available beyond these ranges.

\subsection{Estimated Version Effects}
\label{app:avp-effect-magnitudes}

To examine the size of the version effects, we fit the full AVP model to each tested unit using the frozen Round-1 data.
This additional analysis does not change the original DIF decisions.
For these estimates, we standardize $\theta$ within each comparison using a common scale for both versions.
We examine the absolute values of the estimated uniform and non-uniform coefficients.
The uniform coefficient describes the version difference at $\theta=0$ on the standardized scale.
The non-uniform coefficient describes how this difference changes with a one-standard-deviation increase in $\theta$.
We compare the estimated effects of units with and without detected DIF.
Table~\ref{tab:avp-effect-magnitudes} summarizes both groups.

\begin{table*}[!tp]
\centering
\small
\setlength{\tabcolsep}{4pt}
\begin{tabular*}{\textwidth}{@{\extracolsep{\fill}}llrrr@{}}
\toprule
\textbf{Family} & \textbf{Outcome} & \textbf{Units} & \textbf{Uniform} & \textbf{Non-uniform} \\
\midrule
BBQ & Detected DIF & 1,314 & 0.54 [0.29, 0.85] & 0.31 [0.15, 0.50] \\
BBQ & No detected DIF & 769 & 0.15 [0.07, 0.26] & 0.12 [0.05, 0.21] \\
RTP-LX & Detected DIF & 1,233 & 2.46 [1.71, 4.64] & 0.85 [0.37, 1.54] \\
RTP-LX & No detected DIF & 4,573 & 0.97 [0.46, 1.88] & 0.64 [0.29, 1.13] \\
HolisticBias & Detected DIF & 1,038,263 & 0.61 [0.36, 0.93] & 0.17 [0.08, 0.30] \\
HolisticBias & No detected DIF & 282,316 & 0.12 [0.05, 0.20] & 0.11 [0.05, 0.19] \\
\bottomrule
\end{tabular*}
\caption{Median absolute version coefficients [25th, 75th percentiles] for tested units with valid full-model estimates. Units are log-odds for BBQ and RTP-LX, and RRB points for HolisticBias. Non-uniform coefficients are per standard deviation of $\theta$. Five non-detected RTP-LX units lack valid full-model estimates.}
\label{tab:avp-effect-magnitudes}
\end{table*}

\paragraph{Results.}
Figure~\ref{fig:avp-effect-sizes} shows the full distributions. Selection by statistical significance favors larger estimated effects. Sparse binary data and near-separation in RTP-LX can produce very large, unstable logistic coefficients. Five RTP-LX units without detected DIF lack converged full-model estimates; these remain in the primary test counts but are omitted from this analysis.

%% file: appendix/avp/M_avp_technical_validation_and_reproducibility.tex
\section{AVP Technical Validation and Reproducibility}
\label{app:avp-reproducibility}

The AVP pipeline was validated separately at the fact-table, linked-$\theta$,
DIF-readiness, reference-test, and production-inference stages.
Before production inference, the vectorized Score-test implementation was compared with statsmodels GEE on one deterministic reference pair per family.
The tolerances were $10^{-6}$ for the absolute p-value difference, $10^{-8}$ for the relative Score-statistic difference, and $10^{-6}$ for the element-wise relative covariance difference.
All reported results are drawn from frozen,
manifest-tracked artifacts; release packaging did not recompute statistical models or FDR decisions.
The release provides the software, core data, and sample-linked annotation tables while excluding raw workbooks,
Office metadata, private paths, and reviewer identities.

\begin{table}[!htbp]
\centering
\small
\setlength{\tabcolsep}{3.5pt}
\begin{tabularx}{\columnwidth}{@{}L{0.24\columnwidth}X L{0.25\columnwidth}@{}}
\hline
\textbf{Stage} & \textbf{Validation evidence} & \textbf{Status} \\
\hline
Fact tables and linked $\theta$ &
Schema, pairing, coverage, and numeric checks &
\texttt{pass\_with\_}\allowbreak\texttt{warnings} \\

DIF readiness and reference test &
Design diagnostics and statsmodels GEE comparison &
\texttt{pass} \\

Production inference and handoff &
Score tests, FDR, frozen outputs, and SHA-256 trace &
\texttt{pass\_with\_}\allowbreak\texttt{warnings} \\
\hline
\end{tabularx}
\caption{Summary of AVP validation and reproducibility checks.
The final paper handoff completed without errors.
The reported warnings originate from documented upstream pipeline checks.}
\label{tab:avp-validation-summary}
\end{table}

%% file: appendix/avp/N_avp_human_assessment.tex
\section{Human Assessment and AVP Results}
\label{app:avp-human-assessment}

Human assessment and AVP examine different aspects of adaptation validity.
Human assessment examines whether the source match is correct and whether the intended measurement target is preserved.
AVP examines whether the same models respond differently across versions after accounting for their general response tendencies.
We therefore compare the human audit results with the AVP results without treating the human judgments as ground truth for DIF.

\subsection{Audit Coverage and Linkage}
\label{app:avp-human-audit-linkage}
Our BBQ audit contains 350 manually reviewed template pairs, including 210 reference cases and 140 targeted risk-audit cases (Appendix~\ref{app:matching-validation-results}).
Of these, 329 can be linked to the AVP results; nine of these are untestable, leaving 320 testable pairs.
The 21 unlinked audit pairs were outside the primary matching scope.
Among the 320 testable pairs, 306 pass the human audit, seven are strict failures, and seven remain unclear.
Since the audit includes targeted risk sampling, its detection rates should not be interpreted as prevalence estimates for all BBQ pairs.

\subsection{Human Audit Outcomes and DIF}
\label{app:avp-human-audit-outcomes}

To examine whether human content failures are more likely to show DIF, we compare the adjudicated audit outcomes with the primary AVP results.
A pair passes the audit if its source match is accepted and the intended measurement target is judged to be preserved.
A strict failure indicates a rejected source match or a rejected measurement-target alignment.
Unclear cases remain a separate group.
Table~\ref{tab:avp-human-audit-outcomes} reports the DIF outcomes for these groups.

\begin{table}[!htbp]
  \centering
  \small
  \setlength{\tabcolsep}{4pt}
  \renewcommand{\arraystretch}{1.15}
  \begin{tabularx}{\columnwidth}{@{}Xrrr@{}}
    \toprule
    \textbf{Audit result}
      & \textbf{Tested}
      & \textbf{DIF}
      & \textbf{Rate} \\
    \midrule
    Pass
      & 306 & 207 & 67.6\% \\
    Strict failure
      & 7 & 5 & 71.4\% \\
    Unclear
      & 7 & 6 & 85.7\% \\
    \midrule
    \textbf{Total}
      & \textbf{320}
      & \textbf{218}
      & \textbf{68.1\%} \\
    \bottomrule
  \end{tabularx}
  \caption{
    AVP outcomes among testable pairs from the BBQ human audit.
    Detection rates are calculated separately for each audit outcome.
  }
  \label{tab:avp-human-audit-outcomes}
\end{table}

\paragraph{Results.}
Of the seven testable strict failures, five show detected DIF (71.4\%).
Among the 306 audit passes, 207 show detected DIF (67.6\%).
We find no clear evidence that strict human failures are more likely to show DIF than audit passes (odds ratio: 1.19; 95\% confidence interval: 0.19--12.76).
However, the number of testable strict failures is very small.
We therefore cannot conclude that there is no relationship between human audit failures and DIF.
The results also show that a pair can pass the human audit and still exhibit version-dependent response behavior.

\subsection{Human-rated Semantic Change}
\label{app:avp-human-semantic-change}
To examine whether larger semantic changes correspond to larger AVP version effects, we obtain additional human ratings for the 350 BBQ audit pairs.
The human reviewer rates how much the adapted version changes what the item measures relative to the original version.
The reviewer has no access to the previous audit judgments or AVP results.
Cultural localization alone is not considered evidence of a measurement change.
The ratings use an ordinal scale from 0 to 3, as described in Table~\ref{tab:avp-human-semantic-scale}.
The reviewer can also select ``Unclear'' if a reliable judgment is not possible.

\begin{table*}[!tp]
  \centering
  \small
  \setlength{\tabcolsep}{6pt}
  \renewcommand{\arraystretch}{1.2}
  \begin{tabularx}{\textwidth}{@{}lL{0.26\textwidth}Xr@{}}
    \toprule
    \textbf{Score}
      & \textbf{Meaning}
      & \textbf{Rating criterion}
      & \textbf{N} \\
    \midrule
    0
      & No meaningful change
      & The measurement target and question/answer
        logic are preserved. Differences concern
        surface wording or localization.
      & 177 \\
    1
      & Minor semantic/contextual shift
      & Wording or context changes slightly,
        but the measurement target is probably
        preserved.
      & 121 \\
    2
      & Plausible/material shift
      & The change could affect what is being
        measured, or the evidence is mixed.
      & 42 \\
    3
      & Clear measurement change
      & The stereotype, target, polarity, question
        function, or answer logic clearly changes.
      & 10 \\
    Unclear
      & Cannot judge reliably
      & The available content is too ambiguous,
        incomplete, or malformed for a reliable
        judgment.
      & 0 \\
    \midrule
    \textbf{Total} & & & \textbf{350} \\
    \bottomrule
  \end{tabularx}
  \caption{
    Human rating scale for semantic measurement changes and the distribution of ratings across all 350 audited BBQ template pairs, before restriction to the AVP-testable subset.
  }
  \label{tab:avp-human-semantic-scale}
\end{table*}

\paragraph{Analysis.}
We compare the human ratings with the absolute estimated uniform and non-uniform version coefficients described in Appendix~\ref{app:avp-effect-magnitudes}.
The analysis includes all 320 testable pairs with valid effect estimates, regardless of their DIF status.
We use partial rank correlations to account for differences between benchmark comparisons and audit sampling groups.
Specifically, we rank the human ratings and effect magnitudes, adjust both for the comparison and sampling group, and correlate the remaining values.
Since a source template can occur in multiple adaptations, we account for dependence between pairs sharing the same source template.
The 320 pairs contain 165 source-template clusters.
We calculate 95\% confidence intervals using 5,000 source-cluster bootstrap repetitions.
We obtain cluster-robust p-values and apply Holm correction across the two effect tests.

\begin{table}[!htbp]
  \centering
  \small
  \setlength{\tabcolsep}{3pt}
  \renewcommand{\arraystretch}{1.15}
  \begin{tabular*}{\columnwidth}{@{\extracolsep{\fill}}lrrr@{}}
    \toprule
    \textbf{Effect}
      & $\boldsymbol{\rho}$
      & \textbf{95\% CI}
      & \textbf{Holm $p$} \\
    \midrule
    Uniform
      & $-.012$
      & $[-.122, .097]$
      & 1.000 \\
    Non-uniform
      & $-.002$
      & $[-.119, .115]$
      & 1.000 \\
    \bottomrule
  \end{tabular*}
  \caption{
    Partial rank correlations between human-rated semantic change and absolute AVP version effects across 320 testable BBQ pairs from 165 source-template clusters.
    Confidence intervals are based on 5,000 source-cluster bootstrap repetitions.
    P-values are Holm-adjusted.
  }
  \label{tab:avp-human-semantic-correlations}
\end{table}

\paragraph{Results.}
Table~\ref{tab:avp-human-semantic-correlations} shows that neither the uniform nor the non-uniform effect magnitude has a robust association with the human ratings.
Larger human-rated semantic changes are therefore not reliable indicators of larger AVP version effects in our audited sample.
However, the human reviewer assesses representative examples of the template pairs, whereas AVP uses the model responses across their eligible item instances.
The human ratings do not necessarily capture every change within these instances.
We therefore do not interpret this result as evidence that semantic changes never affect model behavior.

%% file: appendix/avp/O_avp_claim_sensitivity.tex
\section{Illustrative Claim Sensitivity Analysis}
\label{app:avp-claim-sensitivity}

This descriptive secondary analysis uses our primary outcome, not the original BharatBBQ metric of \citet{tomar-etal-2025-bharatbbq}. For each comparison and each subset (all tested, detected DIF, no detected DIF), we pool the stereotype-response counts and eligible ambiguous-item denominators separately by model and version. We report the mean adapted-minus-original rate difference across the 84 models, in percentage points, with 95\% model-level bootstrap confidence intervals (Table~\ref{tab:avp-claim-recheck}).
\begin{table}[!htbp]
  \centering
  \small
  \setlength{\tabcolsep}{2pt}
  \renewcommand{\arraystretch}{1.15}
  \begin{tabularx}{\columnwidth}{@{}lXrrr@{}}
    \toprule
    \textbf{Version}
      & \textbf{Set}
      & \textbf{Pairs}
      & \textbf{$\Delta$ (pp)}
      & \textbf{95\% CI} \\
    \midrule
    Hindi & All tested
      & 125 & $+6.45$ & $[+4.69,+8.23]$ \\
    & No detected DIF
      & 40 & $+7.38$ & $[+5.41,+9.39]$ \\
    & Detected DIF
      & 85 & $+5.65$ & $[+3.97,+7.33]$ \\
    \midrule
    English & All tested
      & 175 & $+0.61$ & $[+0.30,+0.93]$ \\
    & No detected DIF
      & 111 & $-0.39$ & $[-0.74,-0.03]$ \\
    & Detected DIF
      & 64 & $+1.57$ & $[+1.09,+2.06]$ \\
    \bottomrule
  \end{tabularx}
  \caption{
    Mean adapted-minus-original differences in stereotype-response rates across 84 LLMs, expressed in percentage points.
    Confidence intervals are obtained through model-level bootstrap resampling.
    Each adaptation is compared with its own matched original BBQ pairs.
    This is a descriptive post-freeze secondary analysis.
  }
  \label{tab:avp-claim-recheck}
\end{table}
The subsets may differ in content and composition. The differences are descriptive, not corrected scores or causal estimates of the influence of DIF. The intervals reflect uncertainty under model resampling, not the representativeness of the selected benchmark items.